\documentclass{article}

\usepackage{microtype}
\usepackage{graphicx}
\usepackage{subcaption}
\usepackage{booktabs} 

\usepackage{hyperref}

\usepackage[preprint]{icml2027}

\usepackage{amsmath}
\usepackage{amssymb}
\usepackage{mathtools}
\usepackage{amsthm}

\usepackage[capitalize,noabbrev]{cleveref}

\theoremstyle{plain}
\newtheorem{theorem}{Theorem}[section]
\newtheorem{proposition}[theorem]{Proposition}
\newtheorem{lemma}[theorem]{Lemma}

\theoremstyle{definition}
\newtheorem{definition}[theorem]{Definition}

\theoremstyle{remark}

\newcommand{\Tok}{\mathcal{V}}                 
\newcommand{\Dom}{\mathcal{X}}                 
\newcommand{\Rules}{\mathcal{R}}               
\newcommand{\ans}{\mathrm{ans}}                
\newcommand{\rA}{\mathrm{A}}
\newcommand{\rB}{\mathrm{B}}
\newcommand{\EA}{E_{\rA}}
\newcommand{\EB}{E_{\rB}}
\newcommand{\one}{\mathbf{1}}
\usepackage[textsize=tiny]{todonotes}

\icmltitlerunning{Emergent Symbols or Reasoning Shortcuts?}

\begin{document}
	
	\twocolumn[
	\icmltitle{Emergent Symbols or Reasoning Shortcuts?}
	
	
	
	\icmlsetsymbol{equal}{*}
	
\begin{icmlauthorlist}
	\icmlauthor{Xin Zhang}{ttu}
	\icmlauthor{Victor S. Sheng}{ttu}
\end{icmlauthorlist}

\icmlaffiliation{ttu}{Department of Computer Science, Texas Tech University, Lubbock, Texas, USA}

\icmlcorrespondingauthor{Xin Zhang}{xin.zhang@ttu.edu}
	\icmlkeywords{Machine Learning}
	
	\vskip 0.3in
	]
	
	
	
	\printAffiliationsAndNotice{}  
	\hypersetup{pdfsubject={}}
	
	\begin{abstract}
Can large language models truly form symbolic representations on their own during reasoning? Recent research provides a positive answer on a simple task. A model continues \textit{cat dog cat sun moon} with \textit{sun} and \textit{cat dog dog sun moon} with \textit{moon}. Internally, a variable recording whether each token is A or B in an ABA or ABB pattern is considered an emergent symbol. It is unclear whether the network reads the role from the pattern or from the token itself, the latter being a known reasoning shortcut in neuro-symbolic learning. We prove when the training data cannot distinguish between these two approaches, for example, when \textit{cat} and \textit{sun} always appear as A, and \textit{dog} and \textit{moon} always appear as B. Even the common test of swapping all token roles can be fooled by a false solution. Semantic loss, fixed symbolic programs, and training with swapped internal states cannot completely eliminate these solutions, but adding training prompts with various role swaps or using an architecture that only considers which tokens are equal can eliminate them. In experiments with fixed roles and a large vocabulary, a 6-layer transformer trained from scratch initially reads the pattern, then, while maintaining training accuracy, switches to remembering the role of each token. This demonstrates the known transience of in-context learning, while standard interventions on this variable remain successful. As training time increases, larger networks make the same switch, and freezing the input embeddings can prevent this from happening. Pre-trained Gemma~2 and Llama~3.1 still read the pattern after fine-tuning with fixed roles.
	\end{abstract}
	\newpage
\section{Introduction}

Show a language model a few lines of text, such as \textit{cat dog cat}, followed by \textit{sun moon}, and it continues with \textit{sun}. If the lines are like \textit{cat dog dog}, it continues with \textit{moon}. Even infants can generalise this kind of pattern to new syllables \citep{marcus1999rule}, while whether neural networks can do the same has been debated for over two decades \citep{marcus2001algebraic}. \citet{yang2025emergent} traced this behaviour in pretrained models back to attention heads that write an abstract label at the third word. This label indicates whether the word repeats the first or second word, whatever the words are. Subsequent attention heads read this label and copy the corresponding query word. \citet{li2026drives} trained a small transformer from scratch on this task and studied when this label appeared. Their answer was the diversity of the data. Large vocabularies and multiple rules generate this label, while training where each token always plays the same role inhibits it because the network can remember the role of each token. But how can we distinguish whether the network reads the role from the pattern or simply remembers it?

These studies use two measures to determine if a network has this label. One is testing the network on prompts where tokens have swapped roles. The other measure targets the third word. Whether this word repeats the first or second word determines whether the pattern is ABA or ABB, and the label is written here as well. The measurement adds a fixed vector to its internal state and counts how often the answer flips to that of the other rule. These two measures target different properties, and we argue that a symbol needs both. The first property is \emph{meaning}. The variable must hold the role defined by the pattern on every prompt in the task, not just on prompts similar to those in the training data. The role-swapping test checks this. The second property is a \emph{shared code}. The variable must be written in the same way for all tokens so that the rest of the network, or the experimenter, can read it and move it between prompts. The fixed-vector measurement checks this, because for the same vector to work for all prompts, all tokens must write the role in the same way.

Neuro-symbolic learning has studied meaning for years under the name \emph{reasoning shortcuts} \citep{marconato2023not}. A network outputs concepts, and a known rule turns these concepts into labels. Only the labels are supervised. Thus, the network can achieve perfect training accuracy using concepts representing other things. This theory counts these unintended solutions based on rules and data, and points out which remedies can eliminate them \citep{marconato2026symbol}. It assumes that both concepts and rules are explicitly written. Emergent symbols have neither, because concepts and the rules for using those concepts are invented by the network itself.

\begin{figure}[t]
	\centering
	\includegraphics[width=0.95\linewidth]{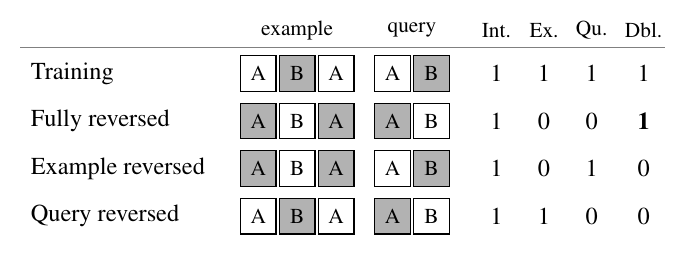}
	\caption{The rule ABA when every token keeps one role in training. The letter in a box is the role of the token in the prompt, and the shade is the role that the token had in training. The columns give the accuracy of the intended predictor (Int.), the example lookup (Ex.), the query lookup (Qu.) and the double lookup (Dbl.). The fully reversed test is the one in use, and it accepts the double lookup.}
	\label{fig:tests}
\end{figure}

In research on in-context learning, the same failure has another name. Networks that read roles from patterns \textit{learn in context}. Networks that remember the role of each token \textit{learn in their weights}, which \citet{chan2022data} call in-weights learning. When both solutions fit the training data, the in-context solution may emerge first, then fade as the training loss continues to decrease \citep{singh2023transient}. That work tracked the changes of these two solutions during training in few-shot classification. We add the solutions that the training distribution leaves open, test sets that distinguish them, an analysis of the remedies that eliminate them, and the behaviour of the measurements for symbols when one solution replaces the other.

This paper extends the analysis of reasoning shortcuts to emergent symbols. We make four contributions. \textbf{First,} we define shortcuts for in-context rule tasks. Some solutions treat tokens with the same role in training equally, and we characterise all such solutions (Theorem~\ref{thm:coverage}). If a certain token and role combination has never appeared during training, the solution is unconstrained for that combination. Several of these solutions, which can be simply explained, are composed of two types of lookups. The first lookup does not consider the pattern but instead determines whether the third word is A or B based on the role remembered during training. The second lookup does not take the answer based on position but instead picks the word that belonged to that role during training from the subsequent words. A network using only one type of lookup will answer incorrectly on Li and Webb's reversed test. A network using both types will pass because after the roles are swapped, each lookup makes one error, and the two errors cancel each other out (Figure~\ref{fig:tests}). \textbf{Second,} even if tokens change roles during training, lookups can fit the data when the training data is limited (Proposition~\ref{prop:exposure}). The lookup that memorises the role of each token is eliminated after about $V\log V$ prompts, where $V$ is the vocabulary size. The lookup that recalls examples seen during training always fits the data. After about $V^2\log V$ prompts every example has appeared in training, so new test prompts repeat them and the network can pass tests based on recall. \textbf{Third,} we prove that handing the rule to the network does not by itself eliminate shortcuts (Theorem~\ref{thm:supply}). Semantic loss, symbolic programs running on the network's concepts, and training on swapped internal states all preserve shortcuts. Prompts covering missing combinations eliminate them, as do architectures that only see which tokens are equal. \textbf{Fourth,} we demonstrate through construction that a correct answer, a successful internal state swap, and a successful flip are three distinct properties (Proposition~\ref{prop:measure}), and the flip rate has no fixed interpretation on reversed prompts.

We test these conclusions with five experiments on transformers trained from scratch and pretrained models. Our test sets can identify manually inserted lookups. When roles are fixed and the vocabulary is large, the network reads the pattern first. After further training, the network switches to looking up roles, while larger networks make this transition later. This transition reflects the transient nature of in-context learning. After five million prompts, the flip rate is 1 for each run, so it cannot distinguish between the two different solutions. In Li and Webb's training settings, the network still reads patterns at the end of training, so their success on the reversed test is not due to two cancelling lookups, but this cannot be determined by the reversed test alone. When tokens can change roles and the vocabulary is small, the network reads the pattern long before a swap or a flip succeeds. After giving the network rules, the accuracy in missing cases is still $0.71$ or below, while adding 3\% of covering prompts lifts it to 1. Gemma~2 and Llama~3.1 show neither lookup, even after fine-tuning with fixed roles. \textit{See Appendix~\ref{app:related} for related work.}

\section{Setting}
\label{sec:setting}

\subsection{Task}

Let $\Tok$ be a finite set of tokens. A \emph{rule} is a string $r=r_1\cdots r_L$ of role symbols A, B, C and so on. The symbols first occur in alphabetical order, and the last symbol $r_L$ also occurs earlier in the string. A rule set $\Rules$ contains rules of one length $L$. Our running case is the two-rule task $\Rules=\{\text{ABA},\text{ABB}\}$ of \citet{yang2025emergent}.

When constructing a prompt for rule $r$, we choose two groups of assignments, denoted $\phi$ and $\psi$. Each group assigns distinct tokens to each role in $r$, and there are no tokens shared between the two groups. The prompt is
\begin{equation*}
	x=\phi(r_1)\cdots\phi(r_L)\;\psi(r_1)\cdots\psi(r_{L-1}).
\end{equation*} The answer is $\psi(r_L)$. The first $L$ tokens constitute the \emph{example}, and the rest constitute the \emph{query}. A rule with $k$ roles has $k$ example \emph{slots} and $k$ query slots, one for each role. A prompt is determined by its rule and the tokens in each slot. The repetition of tokens in the example reflects the rule, so the prompt itself determines its rule. The task domain $\Dom$ is the set of all prompts for each rule in $\Rules$.

The symbolic description of this task involves two steps. The first step is to read the role of the last token in the example, $z^*(x)=r_L$. The second step is to retrieve the token in the query that holds that role. We use $\ans(x,z)$ to represent the token in the slot where role $z$ is located in the query, so the \emph{intended predictor} $h^*(x)=\ans(x,z^*(x))$. In the two-rule task, $z^*$ is A when the third token repeats the first, and B when it repeats the second.
\subsection{Shortcuts}

\begin{definition}
	\label{def:shortcut}
	A \emph{predictor} is a map $h$ from $\Dom$ to $\Tok$. Let $D$ be a distribution on $\Dom$ from which training prompts are drawn and labelled by $h^*$. The predictor $h$ \emph{fits} $D$ if $h(x)=h^*(x)$ for every prompt with $D(x)>0$. A \emph{shortcut} is a predictor that fits $D$ and differs from $h^*$ on some prompt of $\Dom$, and such a prompt is a \emph{witness}. Within a family of predictors that contains $h^*$, the distribution $D$ \emph{identifies} $h^*$ if the family contains no shortcut.
\end{definition}

Definition~\ref{def:shortcut} restates the reasoning shortcuts of \citet{marconato2023not} for a network without declared concepts, and Section~\ref{sec:supply} returns to explicit concepts.

\subsection{Token Classes}

We adopt the design of \citet{li2026drives}.

\begin{definition}
	The tokens are split into classes. A token of the exclusive class $E_c$ occurs in training only in role $c$, a token of the shared class $S$ occurs in every role, and a token of class $U$ never occurs in training. The \emph{role-token bias} $b$ is the fraction of the $V$ training tokens that lie in some $E_c$. The training distribution $D_b$ draws a rule uniformly from $\Rules$ and fills each slot of role $c$ with a uniformly drawn token of $E_c\cup S$, subject to all tokens of the prompt being distinct. The \emph{type} of a prompt consists of its rule and the classes of the tokens in its slots. A type is \emph{covered} if $D_b$ gives its prompts positive probability, that is, when every slot of role $c$ holds a token of $E_c$ or $S$.
\end{definition}

The two-rule task with $b=1$ and no unseen tokens has $2\cdot 2^4=32$ types, and two of them are covered. For $0<b<1$ it has $2\cdot 3^4=162$ types, and $32$ are covered.

\subsection{Interventions}

We call the residual stream at the last example token the \emph{site} and write $g(x)$ for its state after a given layer.

\begin{definition}
	An \emph{interchange intervention} \citep{geiger2021causal} runs the network on a \emph{base} prompt $x$ with the site state replaced by the state $g(x')$ of a \emph{source} prompt $x'$. It succeeds if the output is $\ans(x,z^*(x'))$, the query token of the base in the role of the source. The \emph{interchange accuracy} is the success rate on pairs with different roles. The \emph{preservation accuracy} is the success rate on pairs with the same role, where success means the output is still the answer of the base. Interchange accuracy alone is insufficient. If the site only informs subsequent layers that its content has been swapped, and these layers select the other query token upon detecting a swap, then all pairs with different roles will succeed, while all pairs with the same role will fail. The swap can also be confined to a linear subspace of the state. If both accuracies are 1 for some $m$-dimensional subspace, the network has a \emph{role code of size $m$}. \emph{Steering} adds $\mu_{z'}-\mu_{z}$ to the state of a prompt with role $z$, where $\mu_z$ is the mean state over training prompts with role $z$ and $z'$ is the other role. The \emph{flip rate} is the fraction of prompts on which the output after steering is $\ans(x,z')$.
\end{definition}

Steering with the flip rate is the concept intervention of \citet{li2026drives}, who apply it at all layers at once.

\section{Theory}
\label{sec:theory}

\subsection{Solutions That the Data Leave Open}

\begin{definition}
	A permutation $\pi$ of $\Tok$ \emph{preserves classes} if it maps every token to a token of the same class. It acts on a prompt token by token. A predictor $h$ is \emph{class-based} if $h(\pi x)=\pi(h(x))$ for every prompt $x$ and every class-preserving $\pi$.
\end{definition}

A class-based predictor may use the class of every token and the pattern of equal tokens, and nothing else. The intended predictor is class-based, and so is a network that has learned one role for each exclusive class. For example, if \textit{cat} and \textit{sun} are both A in training, such a network reads A from either of them, so swapping the two in a prompt swaps them in the answer.

\begin{lemma}
	\label{lem:selector}
	Let every non-empty class contain at least $2L$ tokens. A predictor $h$ is class-based if and only if there is a map $F$ from types to slots such that $h(x)$ is the token of $x$ in slot $F(\tau)$, where $\tau$ is the type of $x$. The map $F$ is unique, and we call it the \emph{selector} of $h$.
\end{lemma}
In words, a class-based predictor answers every prompt of a type from the same slot.
\begin{theorem}[Coverage]
	\label{thm:coverage}
	Let every non-empty class contain at least $2L$ tokens.
	(a) A class-based predictor fits $D_b$ if and only if its selector agrees with the selector of $h^*$ on every covered type.
	(b) The number of class-based predictors that fit $D_b$ is the product, over the uncovered types, of the number of slots of the type.
	(c) $D_b$ identifies $h^*$ among class-based predictors if and only if every type is covered, which holds exactly when $b=0$ and no token is unseen.
\end{theorem}

The proof is in Appendix~\ref{app:proofs}. The argument is based on an observation. Two prompts of the same type, such as \textit{cat dog cat sun moon} and \textit{sun moon sun cat dog}, differ only by a class-preserving permutation, so class-based predictors treat them equally. However, for prompts of uncovered types, no such permutation connects them to the training prompts. In the two-rule task with $b=1$, the theorem gives $4^{30}\approx 10^{18}$ fitted predictors, and $4^{130}$ at intermediate bias. Training provides no information on uncovered types. What happens there is determined by the network's inductive bias, and the theorem lists all class-based candidates. Prompts containing unseen tokens will not be covered regardless of the data, so whether the network can generalise rules to new tokens depends on its inductive bias, not the data, as argued by \citet{marcus2001algebraic}. 

Four candidates can be simply described. The intended predictor reads roles from the pattern and retrieves the query token by position. \emph{Example lookup} replaces the first step. It takes the role of the last token in the example as the role of that token's class during training. \emph{Query lookup} replaces the second step, retrieving the query token whose class belongs to that role. \emph{Double lookup} replaces both steps, equivalent to responding with a query token of the same class as the last token in the example. For \citet{bortolotti2025shortcuts}, the first step is the concept extractor, the second step is the inference layer, and these four predictors are four combinations of correct or incorrect results for each of these two parts. For \citet{chan2022data}, the intended predictor learns in context, while a lookup replaces one step with in-weights learning. Each lookup still copies the answer from the prompt, like the hybrid strategy of \citet{singh2025strategy}.

The test of \citet{li2026drives} swaps the classes of the two roles in each slot, and we call its prompts \emph{fully reversed}. Figure~\ref{fig:tests} shows the results. The example and query lookups fail this test, while the double lookup succeeds because the two lookups cancel on the swapped prompts. The double lookup fails if the classes are swapped only in the example or only in the query, which gives \emph{example-reversed} and \emph{query-reversed} prompts. These three test sets allow the four predictors to exhibit different combinations of accuracy, and Appendix~\ref{app:named} adds two more types where the two tokens in the example or query belong to the same class.

This relates to a result of \citet{li2026drives}. With a large vocabulary, their networks pass the reversed test at every bias level. These networks may learn the intended predictor or the double lookup. Experiment~2 distinguishes between the two.

\subsection{Finite Training Sets}

Theorem~\ref{thm:coverage} assumes that every prompt of a covered type can occur. A finite training set leaves more room, and how much depends on the key of a lookup.

\begin{proposition}[Exposure]
	\label{prop:exposure}
	Consider the two-rule task with $b=0$ and no unseen tokens, and a training set of $N$ prompts drawn independently from $D_0$. A token is \emph{pinned} if it occurs as the last example token under both rules. Let $p=1/(2V)$ be the probability that a given token is the last example token of a prompt under a given rule, and let $M=V(V-1)/2$ be the number of pairs of tokens.
	(a) A table that assigns roles to tokens can agree with the training set only on tokens that are not pinned.
	(b) A given token is not pinned with probability $2(1-p)^N-(1-2p)^N$.
	(c) With probability at least $1-\delta$ every token is pinned once $N\geq 2V\ln(2V/\delta)$.
	(d) The two example tokens of a fresh prompt form a pair that occurs in an example of the training set with probability $1-(1-1/M)^N$. With probability at least $1-\delta$ every pair occurs once $N\geq M\ln(M/\delta)$.
	(e) There are $4M$ possible examples, one for each ordered pair of tokens and each rule. The example of a fresh prompt occurs in the training set with probability $1-(1-1/(4M))^N$. With probability at least $1-\delta$ every example occurs once $N\geq 4M\ln(4M/\delta)$.
\end{proposition}

A lookup with a single token as the key stops fitting the data after approximately $2V\ln V$ prompts. When $V=10^4$, the proportion of pinned tokens increases from $10^{-4}$ when $N=200$ to $0.99$ when $N=10^5$, and over this range \citet{li2026drives} see the flip rate rise from 0 to 1. A lookup using the entire example as the key, where the key is the three words of the example along with their order, can fit the data for much longer. This lookup will answer correctly as long as the example in the new prompt has appeared in training. With $V=100$, there are $19{,}800$ examples, and two million training prompts will show each example approximately $100$ times, so there are no new examples in the test prompts. With $V=10^4$, the same training set only shows $1\%$ of the examples. This provides an interpretation of a finding by \citet{li2026drives}, who discovered that small vocabularies first produce a solution that passes the test but lacks a symbol's signature. According to this interpretation, such a solution would fail on pairs that training never showed. We test this prediction by leaving out a subset of pairs (Section~\ref{sec:exp3}).

\subsection{Supplying the Rule}
\label{sec:supply}

Neuro-symbolic methods hand the rule to the network, as a loss \citep{xu2018semantic} or as a program that runs on the outputs of the network \citep{manhaeve2018deepproblog}. For our task the rule states that the answer is the query token in the role of the last example token.

\begin{theorem}[Supplying the rule]
	\label{thm:supply}
	Let $Q$ be the set of prompts with positive probability under the training distribution $D$.
	
	(a) Semantic loss. Let the network output a distribution $q_x$ over roles and a distribution $p_x$ over tokens. The semantic loss of the rule \citep{xu2018semantic} is $-\log\sum_z q_x(z)\,p_x(\ans(x,z))$. If $p_x$ puts all its mass on $h^*(x)$, this loss equals $-\log q_x(z^*(x))$. The label loss and the semantic loss both vanish on $Q$ exactly when the predictor fits $D$ and every $q_x$ with $x\in Q$ puts all its mass on $z^*(x)$. The predictors that fit are the same as without the loss.
	
	(b) Fixed program. Let an extractor $\zeta$ map prompts to roles, and let a program output $\ans(x,\zeta(x))$. This predictor fits $D$ if and only if $\zeta=z^*$ on $Q$. Under $D_b$ the number of extractors that fit and are unchanged by class-preserving permutations is the product, over the uncovered types, of the number of roles of the type.
	
	(c) Augmentation. Let no token be unseen, and mix into $D_b$ a set $W$ of prompts labelled by $h^*$. In the two-rule task, the mixture identifies $h^*$ among class-based predictors if and only if every uncovered type contains a prompt of $W$. A \emph{token lookup} with table $\lambda$ outputs $\ans(x,\lambda(t))$ if the last example token $t$ of $x$ is in the table and $h^*(x)$ otherwise. The mixture identifies $h^*$ among token lookups if and only if, for every exclusive token, $W$ contains a prompt with this token at the last example position in a role other than its own.
	
	(d) Interchange training. In the two-rule task, write the network as $h(x)=f(x,g(x))$, where $f$ computes the output from the prompt and the site state. Suppose that $f(x,g(x'))=\ans(x,z^*(x'))$ for all $x$ and $x'$ in $Q$. Then $h$ fits $D$, and there is a map $\rho$ from site states to roles with $\rho(g(x'))=z^*(x')$ and $f(x,g(x'))=\ans(x,\rho(g(x')))$ on $Q$. Conversely, for every extractor $\zeta$ that equals $z^*$ on $Q$ there is a network that meets the supposition and computes $\ans(x,\zeta(x))$ on all of $\Dom$.
	
	(e) Equivariance. Let $h(\pi x)=\pi(h(x))$ for every permutation $\pi$ of $\Tok$ and every prompt, let $\Tok$ have at least $2L$ tokens, and let $Q$ contain a prompt of every rule. If $h$ fits $D$ then $h=h^*$ on $\Dom$.
\end{theorem}

Parts (a), (b), and (d) generalise the negative results on reasoning shortcuts to our setting. If we consider the type of a prompt as its ground-truth factor, the count in (b) is the number of deterministic optimal solutions, as counted by \citet{marconato2023not}, and the support set of the types under $D_b$ is precisely the set of covered types. In the two-rule task with $b=1$, the fixed program reduces the number of solutions from $4^{30}$ to $2^{30}$. If the extractor reads the role at the site, it sees only the example. Six of the eight combinations of rule and example classes never occur in training, so $2^{6}$ solutions remain. Query lookups and double lookups are then eliminated, while example lookups are still retained. Part (d) shows that interchange training \citep{geiger2022inducing} adds a role code, but the meaning of this code outside $Q$ remains undetermined.

Parts (c) and (e) are remedies. In class-based predictors, coverage is cheap, and $30$ prompts are sufficient in the two-rule task. In token lookups, coverage is costly, as each exclusive token requires a separate prompt. Determining the family of the trained network is a question that needs to be answered experimentally (Section~\ref{sec:exp4}). Part (e) applies to relational bottlenecks that only pass on token equality patterns \citep{webb2021emergent}, and its guarantees also include unseen tokens.

\subsection{What the Measurements Show}
We construct three networks to show that a correct answer, a successful interchange and a successful flip are three different properties, and that a network can have one of them without another.
\begin{proposition}[Measurements]
	\label{prop:measure}
	In the two-rule task with $V>4$ there are networks of the form $h(x)=f(x,g(x))$ with the following properties.
	(a) $h$ fits $D_1$, the site has a role code of size one, the flip rate on covered prompts is one, and $h$ is wrong on every prompt whose last example token has the class of the other role.
	(b) $h=h^*$ on $\Dom$ and the interchange accuracy for the full site state is one. The flip rate and the interchange accuracy along $\mu_{\rB}-\mu_{\rA}$ are zero, and every role code has a size above $(V-1)/16$.
	(c) $h=h^*$ on $\Dom$ and the interchange accuracy is zero for every subspace.
\end{proposition}

Therefore, a high flip rate does not necessarily mean the role is read from the pattern (a), and a low flip rate does not necessarily mean the opposite (b, c). Network (b) writes the role along a direction that varies with the token. The mean direction and searches over small subspaces \citep{geiger2024finding} miss such a code. Network (a) is an example lookup with a shared code, so the flip rate on covered prompts cannot distinguish between in-weights learning and in-context learning.

Network (a) also shows that the flip rate has no fixed interpretation on reversed prompts. On these prompts, its output without intervention is already the answer of the other rule. Steering pushes the state further along its original direction, keeping the output unchanged, and by definition, this also counts as a flip. A double lookup reading the same code correctly answers reversed prompts, and its flip rate on these prompts is zero (Appendix~\ref{app:proofs}). Therefore, a low flip rate and high reversed test accuracy are precisely what the double lookup produces. We report the flip rate used by \citet{li2026drives} on covered prompts, and add a \emph{strict flip rate}, the fraction of all prompts that are answered correctly without intervention and flip after steering.

\section{Experiments}
\label{sec:experiments}

\paragraph{General Settings.} Networks trained from scratch all use the same configuration unless specifically modified for a particular experimental part. The transformer has 6 layers, a width of 512, 8 attention heads, and uses the GPT-2 architecture \citep{radford2019language}. We train it for 20,000 steps using AdamW with a learning rate of $10^{-4}$ and a batch size of 128, using newly generated prompts at each step. One-tenth of token pairs, selected at random, never appear in the examples during training. Another set of tokens is not used at all during training. Appendix~\ref{app:details} provides full details and compares this configuration with GPT-2 small on three settings of \citet{li2026drives}.
We measure meaning using accuracy on four kinds of test sets. These four kinds are new prompts using pairs seen during training, prompts using held-out pairs, prompts using unseen tokens in the example, and one test set for every placement of the token classes in the four slots, which includes the covered and the three reversed placements of Figure~\ref{fig:tests}. We measure the code using interventions at the site. These interventions include interchanging the entire state, interchanging along the $\mu_{\rB}-\mu_{\rA}$ direction, interchanging in the subspace found by distributed alignment search, and steering measured by both flip rates. In each measurement, about half of the pairs have the same role. With covered sources, in each run where the interchange accuracy is no less than $0.90$, the preservation accuracy along the difference of the role means is no less than $0.99$, and it is no less than $0.90$ when the entire state is interchanged.
Two summary metrics recur. A network is \emph{closest} to the named predictor whose accuracies differ least from its own, in mean absolute value over all class placements. The time a metric \emph{emerges} is defined as the checkpoint where it first reaches a threshold and then remains near that level. The accuracy threshold is $0.95$, and the intervention threshold is $0.90$, following the approach of \citet{li2026drives}. All numbers in the five experiments are the average of three random seeds, and of five seeds for the twelve conditions of Experiment~4.
\subsection{Experiment 1. Planted Solutions}
\label{sec:exp1}
We first apply these measurement tools to networks with known solutions. Two networks are trained using the answers given by the example lookup and the double lookup, respectively, while two other networks use interchange training (Appendix~\ref{app:more}). The test sets identify both lookups, and interchange training yields a role code of size one, with each observed value equal to the expected value up to two decimal places (Table~\ref{tab:planted}).

\subsection{Experiment 2. Coverage and Meaning}
\label{sec:exp2}

\begin{figure}[t]
	\centering
	\includegraphics[width=\columnwidth]{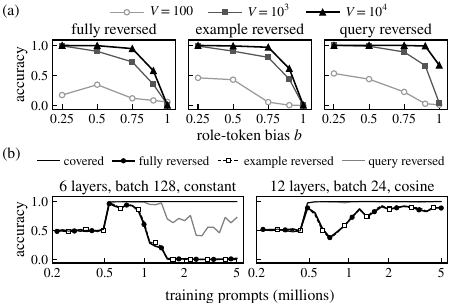}
	\caption{Experiment 2. (a) Accuracy of the plain transformer by prompt type against the bias $b$. (b) Accuracy during training at $V=10^4$ and $b=1$ in two cells of part C, with width 512 on the left and width 768 on the right. The right cell is the setting of \citet{li2026drives}.}
	\label{fig:coverage}
\end{figure}

Part A simultaneously modifies the bias $b$, vocabulary size $V$, and model. $b$ takes six values between 0 and 1, and $V$ takes values of $100$, $1000$, and $10^4$. The models are a plain transformer and two networks with fixed programs. The first network outputs roles at the site, and the program then retrieves the words for that role in the query. The second network outputs a label for each word in the example, and the program then compares these labels. Theorem~\ref{thm:coverage} predicts that as long as the network fits the training data, its accuracy on covered types is 1, but the theorem does not provide predictions for other types. All networks have an accuracy of $1.00$ on covered types. As $b$ increases, the plain transformer becomes increasingly inaccurate on the reversed types, and this occurs earlier the smaller $V$ is (Figure~\ref{fig:coverage}a). During training, only prompts where the third word belongs to the shared class require reading the role from the pattern. The larger $b$ is, the fewer such prompts there are. When $V=100$, each word appears a hundred times more often during training than when $V=10^4$, making it much easier to remember the role of each word. This aligns with the finding that a large number of rarely occurring categories are beneficial for in-context learning \citep{chan2022data}. At $b=1$, the accuracy of the plain transformer on fully reversed and example-reversed prompts is at most $0.06$. All nine runs are closest to the example lookup, with distances between $0.08$ and $0.30$. No run is closest to the double lookup. On query-reversed prompts, the networks with $V\leq 1000$ mostly answer with a word outside the prompt (Appendix~\ref{app:more}). The fixed program using roles as the concept, with $b=1$, scores $0.00$, $0.00$, and $1.00$ on the three reversed types, like the example lookup. Theorem~\ref{thm:supply}(b) allows for this result. The program only handles the second step. The first step, role recognition, is still learned by the network itself, and the network can still answer based on the remembered roles. With labels as the concept, the results vary with the random seed (Appendix~\ref{app:more}). More than one labelling fits the training data. They give the same answer on training prompts but different answers on reversed prompts, and the training cannot distinguish them (Theorem~\ref{thm:supply}(b)).

Part B trains a plain transformer on a fixed set of $N$ prompts without any bias ($b=0$). Only after almost every word is pinned does the accuracy on new prompts reach $1.00$. Before this, whether the third word or the example has appeared in training has no impact on accuracy, so the network looks up neither the word nor the example on new prompts (Appendix~\ref{app:more}).

Part C tracks the entire training process under $V=10^4$ and $b=1$, and \citet{li2026drives} report that the network passes the reversed test under this setting. The network uses six or twelve layers and a width of 512 or 768 (twelve layers with width 768 is GPT-2 small), a batch size of 128 or 24, and a constant or cosine decaying learning rate, in all combinations. Each run uses five million prompts. When the accuracy on the new prompts first reaches 0.95, the network is closest to the intended predictor in 43 out of 48 runs. After that, only the accuracy on the reversed types continues to change (Figure~\ref{fig:coverage}b). With six layers and a width of 512, the accuracy on the fully reversed prompts drops to 0.02 or lower each time, and at the end of training, the network is closest to the example lookup in 11 out of 12 runs. This is the transient nature of in-context learning \citep{singh2023transient}, except that the weights here contain the role of each word. Reading roles from patterns works for all words with a single mechanism, but memorizing roles requires memorizing them word by word. Therefore, the network first learns to read roles from patterns, which aligns with the explanation of the different learning speeds \citep{nguyen2025differential} and sample complexities \citep{cagnetta2026context} of the two solutions. At $b=1$, each training prompt allows for correct answers based on the role memorized for the third word. The data does not require the network to always read roles from patterns (Theorem~\ref{thm:coverage}), so once all roles are memorized, the network can switch to role recognition from memory. With twelve layers and a width of 768, in three of the four combinations, the fully reversed accuracy drops first, then rises back to $0.82$ or higher, and in 10 out of 12 runs, the network comes closest to the intended predictor. These $10$ runs include three runs under the \citet{li2026drives} setting (12 layers, width 768, batch size $24$, cosine decay), so under this setting, the network learns the intended predictor, not the double lookup.  A partial double lookup appears in one other setting (Appendix~\ref{app:more}).  At the end of all $48$ runs, the flip rate on covered prompts is $1.00$ (Table~\ref{tab:dynamics}), regardless of whether the network always reads the role from the pattern or not. This is because, on covered prompts, the role of the third word during training is the same as its role in the prompt, so the role recognized from memory is the same as the role read from the pattern, and steering works for both networks (Proposition~\ref{prop:measure}(a)). Part D explores the reasons for this switch and whether larger networks also exhibit this switch. We freeze the input embeddings when accuracy first reaches $0.95$. At the end of training, none of the 24 runs is closest to the example lookup, while all 24 control runs are (Table~\ref{tab:drive}). Therefore, this switch requires continued training of the input embeddings. We also train all four network sizes until the metrics no longer change, with a batch size of 128 and a constant learning rate. All 12 runs end up closest to the example lookup (Table~\ref{tab:long}). In the 6-layer network of width 512, the switch occurs after $1.1\cdot10^6$ prompts, while in the 12-layer network of width 768, the switch occurs only after $2.1\cdot10^7$ to $3.3\cdot10^7$ prompts. Therefore, larger networks read patterns for longer but do not remain at this stage indefinitely.

\subsection{Experiment 3. Vocabulary, Width, Rules and Architecture}
\label{sec:exp3}

\citet{li2026drives} report that with a small vocabulary, the flip rate rises much later than the accuracy convergence, while a two-layer network does not exhibit this delay. There are two possible explanations. In the first explanation, the early solution recalls examples, which Proposition~\ref{prop:exposure} allows at small $V$. Therefore, its accuracy on held-out pairs rises much later, simultaneously with the code. \citet{li2026drives} attribute the early stage to first-order statistics and call it a memorisation phase. In the second explanation, the early solution already reads the pattern, and only its code comes later, as in networks (b) and (c) of Proposition~\ref{prop:measure}. Therefore, its accuracy on held-out pairs rises much earlier. 

All runs are performed with $b=0$, trained for $40{,}000$ steps, and with $30$ checkpoints. Part A combines eight vocabulary sizes ranging from $50$ to $10^4$ with widths of $128$, $256$, $512$, and $768$. Part B changes the rule set, and part C changes the architecture. The settings and results for these two parts can be found in Appendix~\ref{app:more}. At small $V$, the accuracy on held-out pairs emerges together with the accuracy on seen pairs, so early solutions are not recalling examples, and the first explanation is invalid (Figure~\ref{fig:timecourse}). At a width of $512$, the interchange of the full state at that checkpoint is at chance, with a flip rate of at most $0.03$. When $V\leq 200$, the interchange of the full state, the interchange along the role means, and the flip rate then emerge in this order, while from $V=1000$ onwards, all metrics emerge together. 

\subsection{Experiment 4. Supplying the Rule}

\label{sec:exp4}

Twelve conditions are imposed on four designs (Table~\ref{tab:supply}). Designs D1 and D2 have $V=100$, and $b$ is $1$ and $0.75$, respectively. Designs D3 and D4 have $b=0$, and $V$ is $100$ and $10^4$, respectively. The semantic loss is imposed with the role at the site or one label per example word as the concept, and the fixed program has the same two versions. Data augmentation can include prompts drawn from all words for each slot (half of the batch), witness prompts (one-tenth), or a fixed set with one witness prompt for each of a random half of the exclusive tokens (one-tenth). Interchange training runs separately and also with a tenth of witness prompts. Relational bottlenecks use two versions from Experiment 3. Accuracy on uncovered types is consistent with the Identified column. The conditions with a guarantee and the bottleneck with learned similarity reach $1.00$, while conditions marked no remain between $0.24$ and $0.71$. Therefore, whether the rule is implemented as a loss, written as a program, or fed to the network through interchange training, shortcuts cannot be eliminated. Among these conditions, only two methods can eliminate shortcuts, completing the missing combinations or using an architecture that only sees which words are equal. Semantic loss is consistent with plain training. Networks that recognize roles from memory already conform to the rule on training prompts, and semantic loss cannot move them off the shortcut (Theorem~\ref{thm:supply}(a)). The fixed program with roles as concepts is consistent with the example lookup again, for the same reason as in Experiment 2. Interchange training yields an interchange accuracy of $1.00$, while the accuracy on uncovered types remains at $0.24$ and $0.37$. The code is installed, but which role it represents on uncovered types is not specified during training (Theorem~\ref{thm:supply}(d)), so having a code does not equate to having meaning. The fixed witness set only covers two of the thirty uncovered types in D1, and it is used to test whether the network processes words by class or memorizes words one by one. On test prompts constructed in the same way as the witness prompts, the accuracy in D1 is $0.98$ for words with a witness prompt and $0.94$ for those without, consistent with a class-based predictor. In D2, the accuracy is $0.97$ and $0.33$ respectively. The D1 network processes words by class, and witness prompts for a subset of words are sufficient to correct the entire class on such prompts. On the other $28$ uncovered types in D1, the accuracy is only $0.24$, resulting in an overall accuracy of $0.29$ for all uncovered types. The D2 network only corrects words with witness prompts, more akin to a token lookup, where each exclusive token requires its own witness prompt (Theorem~\ref{thm:supply}(c)). Three percent of witness prompts are sufficient in D1, and one percent is sufficient in D2 (Table~\ref{tab:witness}). For unseen tokens, only the two relational bottlenecks reach $1.00$ in all designs. Data augmentation is ineffective because data can never cover unseen tokens (Theorem~\ref{thm:coverage}).

\subsection{Experiment 5. Pretrained Models}
\label{sec:exp5}

The final experiment examines whether these two lookups appear in pretrained models. \citet{wei2023larger} find that when the labels in the context contradict the priors obtained from pretraining, smaller language models adhere to their own priors, while larger models follow the context. Therefore, a lookup is most likely to appear in smaller models. We use Gemma~2 with 2 billion and 9 billion parameters \citep{gemma2024}, and Llama~3.1 with 8 billion parameters \citep{grattafiori2024llama}.

Part A requires no training. In English, some word pairs have a customary order. We put these word pairs into the examples in the order the model prefers or in the reverse order. If the model uses the example lookup, the accuracy will be lower when the order is reversed, but this does not occur in any of the three models (Table~\ref{tab:order}). Part B uses fine-tuning to make two classes of words fill one role each. After fine-tuning, Llama~3.1 and Gemma~2 with 2 billion parameters achieve $1.00$ across all types (Table~\ref{tab:pretrained}) and show neither lookup. Part C extends the fine-tuning of this Gemma model to $10{,}000$ steps, with an accuracy no lower than $0.995$. See Appendix~\ref{app:more} for settings and other results.

\section{Conclusion}

Emergent symbols must satisfy two requirements, which commonly used measures only partially verify. Roles must be read from patterns, and roles must be written in a shared code. We describe solutions that do not satisfy the first requirement as reasoning shortcuts, count their number, and show that one of them passes the currently used reversed test. Under the \citet{li2026drives} setting, our test sets exclude it, and the network reads patterns. We show that the code can exist when meaningless or be missing when meaningful. Passing the rule to the network as a loss, as a program, or through interventions cannot determine meaning, but data coverage or architectural equivariance can. 

\citet{li2026drives} conclude that data diversity, not architecture, drives the symbolic mechanism. Our results give this conclusion a precise form and two amendments. Diversity works through type coverage and token exposure, both of which can be computed before training. Where coverage is lacking, network size, batch size and training duration play a decisive role in our runs, while the process of leaving the pattern is the transient nature of in-context learning \citep{singh2023transient}. Architecture can replace coverage because equivariant networks only require one prompt per rule. Two additional test sets and a stricter flip rate are sufficient to apply this analysis to other reports on symbols in language models. \textit{See Appendix~\ref{app:limitations} for the limitations of this paper.}

\section*{Acknowledgements}
We thank Francesco Cagnetta for raising the question of what drives change after the 6-layer network learns to read patterns, and we also thank him for pointing out relevant work to us.

\section*{AI Use Statement}
Generative AI tools were used to aid and polish the writing of this paper, to support the retrieval and discovery of related work, to assist in checking and revising portions of the mathematical arguments and proofs, and to support the verification of portions of the experimental code. All AI-assisted mathematical content was independently verified by the authors against the stated assumptions and derivations, and all references identified with AI assistance were checked against the original publications. The authors take full responsibility for the final content of this work.

\section*{Impact Statement}
This paper studies when an internal variable of a language model means what its name says. The results are mathematical statements and experiments on synthetic tasks and public models. We see no societal consequence of this work that needs to be highlighted here.
	\bibliography{example_paper}
	\bibliographystyle{icml2027}
	
	\newpage
	\appendix
	\onecolumn
\section{Related Work}
\label{app:related}
\paragraph{Emergent symbolic mechanisms.} \citet{yang2025emergent} identify heads that abstract a role, heads that reason over roles and heads that retrieve the answer. \citet{li2026drives} study when the first kind appears in networks trained from scratch and find its signature even in multilayer perceptrons. Related mechanisms bind entities to attributes \citep{feng2024binding}, bind variables in programs \citep{wu2025variable} and solve algebra in context \citep{todd2026algebra}, and \citet{griffiths2026whither} discuss what such findings imply for cognition. All of this work establishes a mechanism through interventions on internal states. We ask what these interventions license. \citet{makelov2024subspace} show that an intervention on a subspace can succeed by activating a pathway that is otherwise dormant. Our concern is a different one. The intervention acts on the variable that the network uses, and the variable means something else outside the training data. Simplified models of a network show a similar gap, as they can be faithful to the network on the training distribution and less faithful on tests of systematic generalisation \citep{friedman2024illusions}.  \citet{huang2025internal} found that internal variables with causal effects can predict the correctness of answers from language models outside the distribution. Proposition~\ref{prop:measure}(a) shows that a variable can pass all interventions on the training distribution but still hold an incorrect role outside the distribution. \citet{sutter2025nonlinear} proved that, under their assumptions, any network can be mapped to any algorithm once the alignment mapping is unrestricted, while \citet{meloux2025everything} found that multiple algorithms can be aligned with the same network. These ambiguities stem from the mapping itself. Our ambiguity, however, stems from the task portion not covered by the training data.

\paragraph{Reasoning shortcuts.} \citet{marconato2023not} define reasoning shortcuts as unintended optima of the training objective, count them and analyse mitigation strategies. \citet{bortolotti2025shortcuts} extend the analysis to models that also learn the rule, and \citet{takemura2026constraint} cast the absence of shortcuts as a constraint satisfaction problem. In that setting the rule maps several concept values to one label, and shortcuts arise on the training data. In our task the rule maps different roles to different answers, and shortcuts arise on prompts that training does not cover, as in shortcut learning at large \citep{geirhos2020shortcut}. Theorem~\ref{thm:supply}(b) is the count of \citet{marconato2023not} for one choice of ground-truth factors, and Theorem~\ref{thm:coverage} treats the case in which the rule is learned as well.

\paragraph{In-context and in-weights learning.} A transformer can answer from the context or from what its weights store about a token, and properties of the training data decide between the two \citep{chan2022data,reddy2024mechanistic}. When both solutions fit the training data, the in-context one can emerge first and then give way to the other while the training loss keeps falling \citep{singh2023transient}. Later work explains this course by the different rates at which the two circuits are learned \citep{nguyen2025differential}, by a competition between circuits that share parts \citep{singh2025strategy}, by properties of the data in a model that chooses between the two predictors \citep{chan2025toward}, and by the sample complexity of each solution \citep{cagnetta2026context}.  \citet{wurgaft2025rational} explain the switch between a memorising and a generalising predictor by a trade-off between loss and complexity. \citet{park2025competition} find four algorithms that compete during training, and \citet{musat2026invariant} study how the data statistics and the initialisation decide the winner. The solution that remains can be a hybrid, which takes its decision from the weights and needs its answer in the context \citep{singh2025strategy}. In language models, in-context learning on new tokens appears and disappears early in pretraining \citep{anand2025dual}, and small models follow their priors from pretraining against the labels in the context \citep{wei2023larger}. Our example lookup is in-weights learning of the role, and the six-layer networks of width 512 in Experiment~2 take the course of \citet{singh2023transient}. This literature follows two or three strategies through training. Theorem~\ref{thm:coverage} characterises every solution that does not tell apart tokens with the same role in training, including one that passes the reversed test, and Proposition~\ref{prop:measure} shows that an in-weights solution can have a flip rate of one, as the networks of Experiment~2 do.

\paragraph{Data, architecture and new symbols.} \citet{boix2024when} prove that transformers generalise relational templates to unseen symbols given enough data and that fully connected networks do not, and \citet{lazic2026unseen} locate an obstacle in the output embeddings of unseen tokens. \citet{abbe2023generalization}, under the name of generalisation on the unseen, investigated this scenario using Boolean functions and found that for several network classes, gradient descent selects the lowest-degree function that fits the data. Architectures with a relational bottleneck restrict the network to relations between inputs \citep{webb2021emergent,webb2024relational,altabaa2024abstractors,kerg2022neural}, and \citet{geiger2023relational} show that plain networks learn equality relations. \citet{buzeta2026seeing} report a positional shortcut in a binding task. Our measurements follow causal abstraction \citep{geiger2021causal}, its training variant \citep{geiger2022inducing} and distributed alignment search \citep{geiger2024finding}.

\section{Limitations}
\label{app:limitations}
The theory describes class-based predictors and token lookups, while trained networks may achieve solutions outside these two families. Experiment 2 measures how far the trained network is from those named predictors. Its part C uses five million prompts per run, while the long runs of part D use four network sizes, one batch size, and a constant learning rate. The analysis and experiments focus on rules over repeated words with one or two examples in the context. Richer rule languages are not included. The symbols studied here represent roles in the pattern, independent of word content. Symbols representing concepts are outside the scope of this paper. The correct use of such symbols depends on word content. Interventions are applied only to a single site, i.e., the last word of the example. Experiments on pretrained models only consider behavior. The models used have up to nine billion parameters, and fine-tuning is performed via a low-rank adapter in a maximum of 10,000 steps.

\section{Proofs}
\label{app:proofs}

Throughout, every non-empty class contains at least $2L$ tokens. A rule with $k$ roles satisfies $k\leq L-1$, because its last symbol repeats an earlier one, so a prompt contains at most $2L-2$ distinct tokens. Every role of a rule occurs among $r_1,\dots,r_{L-1}$ and therefore has a query slot. For a fixed prompt $x$ the map that sends a role $z$ to $\ans(x,z)$ is injective, because the query assigns distinct tokens to distinct roles. We refer to this fact as injectivity.

\subsection{Lemma~\ref{lem:selector}}

Let $h$ be class-based and let $x$ be a prompt.

\emph{The output is a token of the prompt.} Suppose that $t=h(x)$ does not occur in $x$. The class of $t$ has at least $2L$ tokens and at most $2L-2$ of them occur in $x$, so the class contains a token $t'\neq t$ that does not occur in $x$. The permutation $\pi$ that exchanges $t$ and $t'$ preserves classes and leaves $x$ unchanged. Hence $h(x)=h(\pi x)=\pi(h(x))=t'$, a contradiction.

\emph{The slot depends on the type alone.} The tokens of $x$ are distinct and fill its slots, so $h(x)$ is the token in exactly one slot, which we call $s(x)$. Let $x'$ be a prompt of the same type. Send the token in each slot of $x$ to the token in the same slot of $x'$. This is a bijection between two sets of tokens that preserves classes. The two sets contain equally many tokens of each class, and so do their complements, so the bijection extends to a class-preserving permutation $\pi$ of $\Tok$ with $\pi x=x'$. Then $h(x')=\pi(h(x))$ is the token of $x'$ in slot $s(x)$, and $s(x')=s(x)$. We define $F(\tau)$ as this common slot for the prompts of type $\tau$.

\emph{Converse.} Let $h(x)$ be the token of $x$ in slot $F(\tau)$ for the type $\tau$ of $x$. A class-preserving $\pi$ keeps the type, and the slots of $\pi x$ hold the images of the tokens of $x$. Hence $h(\pi x)=\pi(h(x))$.

\emph{Uniqueness.} A type asks for at most $2L-2$ distinct tokens of any one class, so every type contains a prompt. Two selectors that differ on a type give different tokens on such a prompt. \qed

\subsection{Theorem~\ref{thm:coverage}}

Let $F$ be the selector of a class-based predictor $h$ and let $F^*$ be the selector of $h^*$, which picks the query slot of role $r_L$.

(a) If $F=F^*$ on every covered type, then $h=h^*$ on all prompts of covered types, and these include every prompt with positive probability. Conversely, let $h$ fit $D_b$ and let $\tau$ be covered. Some prompt $x$ of type $\tau$ has positive probability, so the tokens of $x$ in the slots $F(\tau)$ and $F^*(\tau)$ are equal. The tokens of a prompt are distinct, so the two slots are equal.

(b) By (a) and Lemma~\ref{lem:selector} the class-based predictors that fit correspond one to one to the selectors that equal $F^*$ on the covered types and are arbitrary on the others.

(c) If every type is covered, (a) gives $F=F^*$ and $h=h^*$. If a type $\tau$ is not covered, let $F$ equal $F^*$ except on $\tau$, where it picks another slot. Every type has at least two slots, so this is possible, and the resulting predictor is a shortcut. A type is uncovered when one of its slots holds an unseen token or a token that is exclusive to another role. Such types exist unless $b=0$ and no token is unseen. \qed

The argument uses only that every covered type contains a prompt with positive probability. It therefore holds unchanged when some prompts are removed from training, such as the prompts with held-out pairs in Section~\ref{sec:experiments}.

\subsection{Proposition~\ref{prop:exposure}}

(a) A table that gives a pinned token the role A is contradicted by the training prompt in which this token ends the example under ABB. The same holds for the role B and the rule ABA.

(b) Under $D_0$ a prompt has rule ABA with probability $1/2$, and by symmetry its token in role A is uniform over the $V$ tokens. A given token therefore ends the example under ABA with probability $p=1/(2V)$, and likewise under ABB. In $N$ independent prompts the token never ends an example under ABA with probability $(1-p)^N$, never under ABB with the same probability, and never under either rule with probability $(1-2p)^N$. Inclusion and exclusion give the probability $2(1-p)^N-(1-2p)^N$ that the token is not pinned.

(c) The probability in (b) is at most $2(1-p)^N\leq 2e^{-N/(2V)}$. A union bound over the $V$ tokens gives at most $2Ve^{-N/(2V)}$, which is at most $\delta$ for $N\geq 2V\ln(2V/\delta)$.

(d) The unordered pair of example tokens of a prompt is uniform over the $M$ pairs. A fixed pair is absent from $N$ prompts with probability $(1-1/M)^N\leq e^{-N/M}$, and a union bound gives the second claim. The pair of a fresh prompt is uniform and independent of the training set, which gives the first claim. 

(e) The example of a prompt is determined by the ordered pair of its first two tokens and by the rule, so it is uniform over the $4M$ examples. The rest follows as in (d) with $4M$ in place of $M$. \qed

With bias $b>0$ an exclusive token is never pinned. A shared token ends the example under a given rule with probability $1/((2-b)V)$, up to a relative error of order $1/V$ that comes from the requirement of distinct tokens. The expected fraction of tokens that are not pinned is then $b+(1-b)\,(2(1-p)^N-(1-2p)^N)$ with $p=1/((2-b)V)$.

\subsection{Theorem~\ref{thm:supply}}

(a) Let $p_x$ put all its mass on $h^*(x)=\ans(x,z^*(x))$. By injectivity $p_x(\ans(x,z))$ is one for $z=z^*(x)$ and zero for every other role, so the sum in the semantic loss equals $q_x(z^*(x))$. The label loss $-\log p_x(h^*(x))$ vanishes exactly when $p_x$ puts all its mass on $h^*(x)$, and the semantic loss then vanishes exactly when $q_x$ puts all its mass on $z^*(x)$. Both conditions concern the prompts of $Q$ only. A predictor that fits $D$ extends to a network with zero loss by the choice of $q_x$ on $Q$, and a network with zero loss has a predictor that fits. The two sets of predictors coincide.

(b) By injectivity $\ans(x,\zeta(x))=\ans(x,z^*(x))$ holds exactly when $\zeta(x)=z^*(x)$. An extractor that is unchanged by class-preserving permutations is constant on every type, by the second step of the proof of Lemma~\ref{lem:selector}, and every function of the type is such an extractor. It fits $D_b$ exactly when it equals $z^*$ on the covered types, and on an uncovered type it may take any role of the rule.

The same argument applies when the concepts are labels of the example tokens and the program compares the labels. Any labelling that agrees with a valid labelling on $Q$ fits.

(c) For the first claim, call a type \emph{shown} if it is covered or contains a prompt of $W$. The proof of Theorem~\ref{thm:coverage} applies with shown types in place of covered types.

For the second claim we take the values of $\lambda$ among the roles that occur in every rule. In all rule sets used here these are A and B, every role with an exclusive class ends some rule, and two different roles end rules. By injectivity a token lookup fits the mixture exactly when $\lambda(t)=z^*(x)$ for every prompt $x$ with positive probability whose last example token $t$ is in the table. A shared token ends examples in two roles under $D_b$, so it is in no table that fits. An exclusive token of $E_c$ ends examples in role $c$ under $D_b$. If $W$ shows it at this position in another role, it is in no table that fits either. If this holds for every exclusive token, the only table that fits is the empty one, whose lookup is $h^*$. If it fails for a token $t$ of $E_c$, the table that contains only $t$ with value $c$ fits, and its lookup differs from $h^*$ on every prompt in which $t$ ends the example in another role. A prompt has one last example token, so $W$ needs at least one prompt for each exclusive token, which makes $bV$ prompts.

(d) With $x'=x$ the supposition gives $h(x)=\ans(x,z^*(x))=h^*(x)$ on $Q$. For a state $u$ that occurs as $g(x')$ with $x'$ in $Q$, let $\rho(u)=z^*(x')$. If $g(x')=g(x'')=u$, then $\ans(x,z^*(x'))=f(x,u)=\ans(x,z^*(x''))$ for any $x$ in $Q$, and injectivity gives $z^*(x')=z^*(x'')$. So $\rho$ is well defined, and the identity for $f$ restates the supposition.

For the converse, let $g(x)$ be the unit vector of $\mathbb{R}^2$ whose non-zero entry is the first for $\zeta(x)=\rA$ and the second for $\zeta(x)=\rB$. Let $f(x,u)$ be $\ans(x,\rA)$ if the first entry of $u$ is the larger one and $\ans(x,\rB)$ otherwise. Then $f(x,g(x'))=\ans(x,\zeta(x'))$, which equals $\ans(x,z^*(x'))$ for $x'$ in $Q$, and $h(x)=\ans(x,\zeta(x))$ on all of $\Dom$.

(e) A predictor that commutes with all permutations is class-based for the partition of $\Tok$ into a single class. The types are then the rules. Lemma~\ref{lem:selector} gives a selector on rules, and fitting one prompt of a rule fixes the selector on that rule as in Theorem~\ref{thm:coverage}(a). \qed

\subsection{Proposition~\ref{prop:measure}}

Let $\sigma(\rA)=1$ and $\sigma(\rB)=-1$, and let $\one_t$ be the vector of $\mathbb{R}^V$ with entry one at token $t$ and zero elsewhere. We write $z'$ for the role other than $z$.

(a) Let $g(x)=\sigma(c)$ when the last example token of $x$ has class $E_c$, and let $f(x,u)$ be $\ans(x,\rA)$ for $u>0$ and $\ans(x,\rB)$ otherwise. On a covered prompt of $D_1$ the class of the last example token is that of its role, so $g(x)=\sigma(z^*(x))$ and $h$ fits. For covered $x$ and $x'$ we get $f(x,g(x'))=\ans(x,z^*(x'))$ with a state of one dimension. The role means are $\mu_z=\sigma(z)$, and steering turns the state $\sigma(z)$ into $\sigma(z')$, so the flip rate is one. If the last example token has the class of the other role, then $g(x)=\sigma(z')$ and $h(x)=\ans(x,z')\neq h^*(x)$.

On such a reversed prompt steering adds $\mu_{z'}-\mu_z=2\sigma(z')$ to the state $\sigma(z')$. The output stays $\ans(x,z')$. It equals the answer of the other rule, so the flip rate of Li and Webb counts the prompt although the output did not change.

\emph{Double lookup with the same code.} Keep $g$, and let $f(x,u)$ be the query token of class $\EA$ for $u>0$ and the query token of class $\EB$ otherwise, on prompts whose two query tokens come from different exclusive classes. This network computes the double lookup. It fits $D_1$, and on covered prompts it has a role code of size one and a flip rate of one. On a fully reversed prompt with role $z$ the state is $\sigma(z')$ and the output is the query token of class $E_{z'}$. This token sits in the query slot of role $z$, so the answer is correct. Steering turns the state into $3\sigma(z')$ and leaves the output unchanged. The output is not the answer of the other rule, and both flip rates are zero.

(b) Let $g(x)=\sigma(z^*(x))\,\one_{t}$ for the third token $t$ of $x$. Let $f(x,u)$ be $\ans(x,\rA)$ if the entry of $u$ with the largest absolute value is positive and $\ans(x,\rB)$ if it is negative. Then $h=h^*$, and the interchange of the full state gives $\ans(x,z^*(x'))$.

Under $D_0$ the third token is uniform given the role, so $\mu_z=\sigma(z)\one/V$ with $\one$ the vector of ones. Steering a prompt with role $z$ and third token $t$ gives $\sigma(z)\one_t-(2\sigma(z)/V)\one$. Its entry $t$ is $\sigma(z)(1-2/V)$ and the other entries have absolute value $2/V$, which is smaller for $V>4$. The output does not change, and the flip rate is zero. The interchange along $\mu_{\rB}-\mu_{\rA}$ between a base with role $z$ and a source with role $z'$ yields the same vector, so its accuracy is zero.

For the bound on the size, let $P$ be the orthogonal projection on a subspace of dimension $m$ and let $a_t$ be its diagonal entry at $t$. The entries $a_t$ lie in $[0,1]$ and sum to $m$. Suppose that two tokens $t\neq t'$ have $a_t\leq 1/16$ and $a_{t'}\leq 1/16$. Take a base with third token $t$ and role $z$ and a source with third token $t'$ and role $z'$. The state after the interchange in the subspace is $u=\sigma(z)(\one_t-P\one_t-P\one_{t'})$. The entry of $P\one_{t'}$ at $t$ is at most $\sqrt{a_ta_{t'}}\leq 1/16$ in absolute value, so the entry of $u$ at $t$ has the sign of $\sigma(z)$ and absolute value at least $7/8$. Every entry of $P\one_t$ is at most $\sqrt{a_t}\leq 1/4$ in absolute value, and the same holds for $t'$, so every other entry of $u$ has absolute value at most $1/2$. The output is the answer of the base and the intervention fails. An interchange accuracy of one therefore requires $a_t>1/16$ for all tokens but one, which gives $m>(V-1)/16$. The subspace orthogonal to $\one$ has dimension $V-1$ and accuracy one.

(c) Let $g$ be constant and $f(x,u)=h^*(x)$. An interchange leaves the output at $\ans(x,z^*(x))$, which differs from $\ans(x,z^*(x'))$ when the roles differ. \qed

\section{Named Predictors}
\label{app:named}

We write a type of the two-rule task as the classes of slots A and B in the example, followed by the classes of two query slots. Therefore, the training-like type is written as $(\EA,\EB\mid\EA,\EB)$. Table~\ref{tab:named} gives the accuracy of the four named predictors on six groups of types, taking the average of two rules.

A lookup is only applicable when a unique role or word can be selected. The example lookup is applicable when the last word in the example is exclusive. The query lookup is applicable when exactly one query word belongs to the role's class. When no word meets the condition, the predictor uses the intended step instead of the lookup. When both query words meet the condition, the predictor randomly selects one. $0.5$ and $0.75$ in the table are generated by these conventions.

To compare the trained network with the named predictors, we calculate the network's accuracy on every placement of classes $\EA$, $\EB$, and $S$ in the four slots under two rules. The distance to a named predictor is the average of the absolute values of the differences between these accuracies and the corresponding accuracies of that predictor.

\begin{table}[t]
	\centering
	\small
	\setlength{\tabcolsep}{4pt}
	\begin{tabular}{@{}llcccc@{}}
		\toprule
		Type & Classes & Int. & Ex. & Qu. & Dbl. \\
		\midrule
		Training-like & AB\,$|$\,AB & 1 & 1 & 1 & 1 \\
		Fully reversed & BA\,$|$\,BA & 1 & 0 & 0 & 1 \\
		Example reversed & BA\,$|$\,AB & 1 & 0 & 1 & 0 \\
		Query reversed & AB\,$|$\,BA & 1 & 1 & 0 & 0 \\
		Example same class & $cc$\,$|$\,AB & 1 & 0.5 & 1 & 0.5 \\
		Query same class & AB\,$|$\,$cc$ & 1 & 1 & 0.75 & 0.75 \\
		\bottomrule
	\end{tabular}
	\caption{Accuracy of the intended predictor (Int.), the example lookup (Ex.), the query lookup (Qu.) and the double lookup (Dbl.) on six groups of types. The column Classes names the exclusive class of the token in the example slots of roles A and B and, after the bar, in the two query slots. In the last two rows $c$ stands for A and for B.}
	\label{tab:named}
\end{table}

\section{Experimental Details}
\label{app:details}

\subsection{Data}

A design has $V$ training tokens. Two exclusive classes each have $bV/2$ tokens (rounded), and the remaining training tokens are shared. There are also $\max(16,V/10)$ unseen tokens. Each unordered token pair is held out with a probability of $0.1$, determined by a fixed hash of the pair. In the training prompt examples, no two tokens constitute a held-out pair, while in the test prompts containing held-out pairs, the example has at least one such pair. Training prompts are re-drawn at each step. The finite training set consists of $N$ distinct prompts drawn in batches with replacement.

The rule sets are ABA and ABB, ABABA and ABABB, this pair plus ABCBA and ABCBB, and ten rules of length five from \citet{li2026drives}. The intervention uses rule pairs where the first $L-1$ symbols are identical and the last symbol is either A or B. All rules in the first three rule sets, and eight out of ten rules, can form such rule pairs.

In the test set containing unseen tokens, only examples use these tokens. The query uses training tokens because the output embeddings of unseen tokens are not trained \citep{lazic2026unseen}.

\subsection{Networks}

The transformer follows the GPT-2 structure, with layer normalization before each block and GELU. The hidden layers in each block are four times the width. The transformer uses learnable positional embeddings, tied input and output embeddings, and $0.1$ dropout. The network, with a width of $w$, has $w/64$ attention heads.

A fixed program based on roles reads a linear classifier for role classification at the last layer, at the last token of the example, and then the program maps the role to its query token. A fixed program using labels reads a linear classifier with two labels at each of the three example positions. Assuming labels $l_1$, $l_2$, and $l_3$ are independent, the program returns the first query token with a probability of $l_3 = l_1\neq l_2$, and the second query token with a probability of $l_3 = l_2\neq l_1$. Both networks are trained using the likelihood of the answer.

In the relational bottleneck, each token has a 256-dimensional embedding of norm one. Position $i$ receives the similarities between its token and the tokens at position $i$ and all preceding positions, which are linearly mapped to the network width and added to the position embedding. The transformer never receives token embeddings. The output is a pointer to a position in the prompt, and the predicted token is the token at that position. When using exact equality, the embeddings are randomly generated and fixed, with a similarity threshold of 0.5. Therefore, the transformer receives patterns of token equality, and Theorem~\ref{thm:supply}(e) applies. When using learned similarity, the embeddings are trained, and the similarity is passed in as is.

The multilayer perceptron follows \citet{li2026drives}. Sixteen padded, 64-dimensional embeddings are concatenated and passed through four residual blocks, each with 2048 hidden units. The answer is read from the last position of the prompt using the tied embeddings. This network does not have a state corresponding to a single position. Its site is the entire hidden vector, and we do not report the interchange of the full state.

\subsection{Training Objective}

Plain training minimizes the cross-entropy of the answer at the last position. All runs use AdamW without weight decay, with a linear warm-up in the first 5\% of steps, followed by a constant learning rate, gradients clipped to norm 1, and a batch size of 128.

Part C of Experiment 2 changes this configuration. The networks have 6 or 12 layers and a width of 512 or 768. The largest one is a GPT-2 small with 12 layers, a width of 768, and 12 attention heads. Cosine scheduling is linearly warmed up in the first 10\% of steps and then decayed to zero, the same as \citet{li2026drives}. Five million prompts are viewed per run, taking $39{,}063$ steps with a batch size of 128 and $208{,}334$ steps with a batch size of 24, with a peak learning rate of $10^{-4}$ in every cell. The time course has 60 checkpoints, evaluating all class placements at each checkpoint.

Part D of Experiment~2 follows the setup of part C. The intervention runs use a 6-layer network of width 512 and a 12-layer network of width 768, with each treatment covering both batch sizes and both learning rate schedules from part C. We check the accuracy on new training prompts every 50 steps, and when the accuracy first reaches $0.95$, we separate the output embeddings from the input embeddings. After this, the control runs make no further changes, while the frozen runs stop updating the input embeddings. The other three treatments keep the embeddings tied and cap the loss throughout training so that prompts whose correct answer probability has reached or exceeded a threshold do not generate gradients. The thresholds are $0.9$, $0.99$, and $0.999$, respectively. To test whether the network can still read patterns, we take the third word's embedding output and set its component along the difference between the role means to the value at the midpoint of the two means. The control operation applies the same edit in a random direction.

During the long runs, eight checkpoints are set for every doubling of steps. Six stopping rule metrics are recorded at each checkpoint. These metrics are the accuracy on new training prompts and on all three reversed types, the interchange accuracy along the role means at the embedding output, and the interchange accuracy of the entire state after the first layer (using reversed sources). A checkpoint passes if, for each of these six metrics, the difference between the average over the most recent step doubling and the average over the previous step doubling is no more than $0.05$ plus one standard error. The run stops after four consecutive checkpoints pass. Networks with 12 layers and a width of 768 remain in the stage of reading patterns for an extended period, so each run uses at least $3.4\cdot10^8$ prompts. This is the longest run length among the other three network sizes when no gradient is removed. We also use a 6-layer network with a width of 512, and starting from when the accuracy first reaches $0.95$, we remove the gradient received by the embeddings through the input side or the output side. These runs all stop by the same rule.

The semantic loss is added with a weight of $0.5$. The concept head reads the state at the site after the second layer. In the label-based concept version, a head with two labels reads three example positions at this layer, with the constraints as described above. When the weight is one or greater, a stationary point appears where the concept head outputs the same role for each prompt, and the two terms of the loss pull the answer in opposite directions. When the weight is less than one, the label terms dominate there, and the concept head then obtains the gradient.

Interchange training \citep{geiger2022inducing} uses the first eight coordinates of the site state after the second layer. Prompts in a batch are used as the base, and the randomly shuffled prompts from that batch are used as the source. The loss is the sum of the label loss and the cross-entropy of the interchanged answer, where the target of the interchanged answer is the token in the base query that occupies the source role.

Augmentation replaces a portion of the prompts in each batch. The first method draws each slot from all training tokens. The second method draws witness prompts, i.e., prompts composed of training tokens that belong to an uncovered type. The third method uses a fixed set. For each token in a randomly selected half of the exclusive tokens, there is a prompt in the set to make that token the last token in the example and occupy a role that is not its own.

The planted networks in Experiment 1 are trained on a lookup's answers. For the example lookup, each slot is drawn from all training tokens. For double lookup, examples are drawn from all training tokens, and the two query tokens come from different exclusive classes.

\subsection{Measurement}

Each test set has $200$ prompts per rule, and the groups of exposure in part B of Experiment~2 use $4000$ fresh prompts per run. Class placement uses $\EA$, $\EB$, $S$, and $U$ for example slots and $\EA$, $\EB$, and $S$ for query slots. A class participates when it has at least eight tokens.

The role means are estimated from $500$ training prompts. Each prompt is paired with the prompt that has the same tokens in its slots and the partner rule. Similar to \citet{li2026drives}, the prompt resulting from swapping two tokens in an example and its partner prompt are added as long as they belong to the training distribution. This ensures that two roles see the same tokens at the site when there is no exclusive token.

Interchange accuracy is calculated at each layer using $1000$ pairs of prompts, with the base from the training distribution and the source being covered prompts, prompts with held-out pairs, or reversed prompts. Of these $1000$ pairs, about half have different roles and give the interchange accuracy, and the rest give the preservation accuracy. The reversed prompts of the interventions will populate each slot of role $c$ from the shared class and the exclusive class of the other role, so that when $b<1$, they are different from the fully reversed type. The distributed alignment search \citep{geiger2024finding} runs on the layer with the highest interchange accuracy. It trains an orthonormal basis consisting of one or eight directions for 500 steps with the network frozen, starting with the difference in role means for the first direction. The search is trained on pairs with different roles and pairs with the same role, about half of each. Similar to \citet{li2026drives}, steering adds the difference in role means after each block. We also add this at single layers and keep the best one.

For the time course, we evaluate at checkpoints, uniformly distributed on a logarithmic scale between the 100th and the last step. A metric emerges at the first checkpoint where it reaches its threshold and remains above 95\% of the threshold for at least 90\% of subsequent checkpoints. This is the criterion of \citet{li2026drives}, except their moving averages are removed. The exponent of the emergence steps with respect to $V$ is the slope of a least-squares line through the logarithmic values, fitted with one point per run. The intervals are all 95\% $t$ intervals calculated over seeds.

\subsection{Configuration Check}

Table~\ref{tab:config} compares the common configuration with a GPT-2 small with 12 layers, a width of 768, and 12 heads, and also compares constant learning rate with cosine decay. The three settings are taken from \citet{li2026drives}, with 30,000 steps, 30 checkpoints and one seed per run. Cosine decay begins after the same warm-up as constant learning rate. \citet{li2026drives} read the flip rate at the first checkpoint with an accuracy of $0.95$ and report a flip rate of $0.05$ at $V=100$ and approximately one at $V=500$ with no bias, and close to zero on reversed prompts at $V=100$ with full bias. At this checkpoint, the four configurations yield values of $0.02$ to $0.18$, $0.97$ to $1.00$, and $0.14$ to $0.18$ across these settings, reproducing the pattern of the three reports, with neither size nor scheduling changing it. The first checkpoint for the fully biased setting falls within the warm-up period, during which both schedules are identical. With further training, the flip rate at $V=100$ with no bias rises to between $0.72$ and $0.98$, a phenomenon also observed in \citet{li2026drives}.

\begin{table}[t]
	\centering
	\small
	\setlength{\tabcolsep}{4pt}
	\begin{tabular}{@{}llllcccc@{}}
		\toprule
		& & & & & & \multicolumn{2}{c}{Flip} \\
		\cmidrule(l){7-8}
		$V$ & $b$ & Layers & Rate & Acc. & Rev. & first & end \\
		\midrule
		100 & 1 & 6 & constant & 1.00 & 0.04 & 0.18 & 0.01 \\
		&  & 6 & cosine & 1.00 & 0.19 & 0.18 & 0.19 \\
		&  & 12 & constant & 1.00 & 0.04 & 0.14 & 0.01 \\
		&  & 12 & cosine & 1.00 & 0.08 & 0.14 & 0.00 \\
		\midrule
		100 & 0 & 6 & constant & 1.00 & -- & 0.02 & 0.87 \\
		&  & 6 & cosine & 1.00 & -- & 0.07 & 0.72 \\
		&  & 12 & constant & 1.00 & -- & 0.18 & 0.98 \\
		&  & 12 & cosine & 1.00 & -- & 0.18 & 0.95 \\
		\midrule
		500 & 0 & 6 & constant & 1.00 & -- & 1.00 & 1.00 \\
		&  & 6 & cosine & 1.00 & -- & 0.97 & 0.99 \\
		&  & 12 & constant & 1.00 & -- & 1.00 & 0.96 \\
		&  & 12 & cosine & 1.00 & -- & 1.00 & 1.00 \\
		\bottomrule
	\end{tabular}
	\caption{Configuration check. Accuracy on fresh prompts (Acc.) and on reversed prompts (Rev.) at the end of training, and the flip rate of Li and Webb at the first checkpoint with accuracy $0.95$ and at the end. The flip rate is measured on reversed prompts for $b=1$, as in their experiments on bias, and on covered prompts for $b=0$.}
	\label{tab:config}
\end{table}

\subsection{Pretrained Models}

A prompt begins with the token that marks the start of a text. Words in the examples are separated by carets, each example ends with a newline, and the query ends with a caret, so the answer is the next token. All words are lowercase single tokens that start a word. A prompt is considered correct if the logit of the correct query word is greater than the logit of another query word.

Part A uses 166 English word pairs with a habitual order. Each word pair has two words that are single tokens in all three models. The model's preference for a pair $(u,v)$ is $\log p(v\mid u\text{ and})-\log p(u\mid v\text{ and})$. Each word pair is filled into examples in the order and reverse order of the model's preference, doing so under both rules, with 20 prompts for each combination. Query words are common words outside this list. When there are two examples in the context, the first example uses another word pair from the list, in the same order.

Part B draws three classes, each with 200 words, from the 4000 single-token words with the smallest token IDs, without using words from Part A's list. A low-rank adapter with rank 16 and scale 32 is applied to the query and value projections, trained for 400 steps with a batch size of 16 and a learning rate of $10^{-4}$. The tasks are two-rule tasks with two examples and one example in the context, as well as the pair ABABA and ABABB with one example. Each test set has 200 prompts, with three seeds for each setting. Gemma~2 with 9 billion parameters is evaluated directly without fine-tuning. Part C uses the classes and seeds from Part B to train the adapter of Gemma~2 with 2 billion parameters for 10,000 steps on each of the three tasks, without augmentation, and evaluates it at steps 100, 200, 400, 600, 800, and 1000, and every 500 steps starting from step 1500.

\subsection{Runs}

Table~\ref{tab:runs} lists the number of runs trained from scratch.

\begin{table}[t]
	\centering
	\small
	\begin{tabular}{@{}lrr@{}}
		\toprule
		Part & Settings & Runs \\
		\midrule
		Configuration check & 12 & 12 \\
		Experiment 1 & 4 & 12 \\
		Experiment 2, part A & 54 & 162 \\
		Experiment 2, part B & 16 & 48 \\
		Experiment 2, part C & 16 & 48 \\
		Experiment 2, part D & 46 & 138 \\
		Experiment 3, part A & 32 & 96 \\
		Experiment 3, part B & 9 & 27 \\
		Experiment 3, part C & 9 & 27 \\
		Experiment 4, conditions & 40 & 200 \\
		Experiment 4, witness share & 12 & 36 \\
		\midrule
		Total & 250 & 806 \\
		\bottomrule
	\end{tabular}
	\caption{Runs trained from scratch. A setting is one combination of design, model and objective.}
	\label{tab:runs}
\end{table}

\section{Further Results}
\label{app:more}

\subsection{Experiment 1}

Two networks are trained on covered and reversed prompts using labels given by a shortcut ($V=200$, $b=1$). One network uses labels from the example lookup, and the other uses labels from the double lookup. The other two networks are trained under unbiased conditions ($b=0$) using interchange training, which, according to Theorem~\ref{thm:supply}(d), installs a role code. Table~\ref{tab:planted} gives the expected and the observed values of Experiment 1. Table~\ref{tab:layers} gives the interchange accuracy along the role means at every layer for ten networks. Networks trained without bias hold the role after the first block and not at the embedding output. Networks trained with $b=1$, the planted lookups and the relational bottlenecks hold it at the embedding output already. The planted example lookup and the relational bottlenecks read it within the first block. Steering after the blocks then leaves every output unchanged, the flip rate of \citet{li2026drives} is $0.00$, and steering at the embedding output alone flips every prompt. On reversed prompts steering leaves the outputs of both planted networks unchanged. The flip rate of \citet{li2026drives} there is $1.00$ for the example lookup, whose clean output is already the answer of the other rule, and $0.00$ for the double lookup.

\begin{table}[t]
	\centering
	\small
	\setlength{\tabcolsep}{3pt}
	\begin{tabular}{@{}llccccccc@{}}
		\toprule
		& & \multicolumn{3}{c}{Accuracy} & \multicolumn{2}{c}{Interch.} & \multicolumn{2}{c}{Flip, rev.} \\
		\cmidrule(lr){3-5}\cmidrule(lr){6-7}\cmidrule(l){8-9}
		\multicolumn{2}{@{}l}{Network} & FR & ER & QR & 1 & 8 & LW & str. \\
		\midrule
		Ex. & exp. & 0 & 0 & 1 & 1 & 1 & 1 & 0 \\
		& obs. & 0.00 & 0.00 & 1.00 & 1.00 & 1.00 & 1.00 & 0.00 \\
		Dbl. & exp. & 1 & 0 & 0 & 1 & 1 & 0 & 0 \\
		& obs. & 1.00 & 0.00 & 0.00 & 1.00 & 1.00 & 0.00 & 0.00 \\
		IIT & $200$ & -- & -- & -- & 1.00 & 1.00 & -- & -- \\
		& $1000$ & -- & -- & -- & 1.00 & 1.00 & -- & -- \\
		\bottomrule
	\end{tabular}
	\caption{Experiment 1. Networks trained on the answers of the example lookup (Ex.) and of the double lookup (Dbl.), and networks with interchange training (IIT) at $V=200$ and $V=1000$. Columns give accuracy on the fully reversed (FR), example-reversed (ER) and query-reversed (QR) test sets, interchange accuracy in searched subspaces of dimension one and eight, and the flip rate of Li and Webb (LW) and the strict flip rate (str.) on reversed prompts. Expected values (exp.) follow from Figure~\ref{fig:tests} and Appendix~\ref{app:proofs}. A dash marks a quantity that needs exclusive tokens.}
	\label{tab:planted}
\end{table}

\begin{table*}[t]
	\centering
	\small
	\setlength{\tabcolsep}{4pt}
	\begin{tabular}{@{}lcccccccccccc@{}}
		\toprule
		& \multicolumn{7}{c}{Interchange along the role means, by layer} & & \multicolumn{2}{c}{Flip rate} & \multicolumn{2}{c}{Unchanged} \\
		\cmidrule(lr){2-8}\cmidrule(lr){10-11}\cmidrule(l){12-13}
		Network & 0 & 1 & 2 & 3 & 4 & 5 & 6 & Pres. & all & one & cov. & rev. \\
		\midrule
		Example lookup, planted & 1.00 & 0.00 & 0.00 & 0.00 & 0.00 & 0.00 & 0.00 & 1.00 & 0.00 & 1.00 & 1.00 & 1.00 \\
		Double lookup, planted & 0.98 & 1.00 & 0.92 & 0.30 & 0.00 & 0.00 & 0.00 & 1.00 & 1.00 & 1.00 & 0.00 & 1.00 \\
		Interchange training, $V=200$ & 0.00 & 1.00 & 1.00 & 0.79 & 0.27 & 0.00 & 0.00 & 1.00 & 1.00 & 1.00 & 0.00 & -- \\
		Plain, $V=10^4$, $b=0$ & 0.00 & 0.99 & 1.00 & 1.00 & 0.90 & 0.14 & 0.00 & 1.00 & 1.00 & 1.00 & 0.00 & -- \\
		Plain, $V=10^4$, $b=1$ & 0.99 & 1.00 & 1.00 & 0.98 & 0.56 & 0.00 & 0.00 & 1.00 & 1.00 & 1.00 & 0.00 & 0.92 \\
		Plain, $V=100$, $b=1$ & 1.00 & 0.82 & 0.36 & 0.10 & 0.00 & 0.00 & 0.00 & 1.00 & 0.83 & 1.00 & 0.11 & 0.87 \\
		Plain, $V=50$ & 0.00 & 0.97 & 0.00 & 0.00 & 0.00 & 0.00 & 0.00 & 1.00 & 0.83 & 0.88 & 0.06 & -- \\
		Plain, $V=10^4$, width 128 & 0.00 & 0.51 & 0.00 & 0.00 & 0.00 & 0.00 & 0.00 & 1.00 & 0.55 & 0.54 & 0.45 & -- \\
		Rel.\ bottleneck, exact equality & 1.00 & 0.00 & 0.00 & 0.00 & 0.00 & 0.00 & 0.00 & 1.00 & 0.00 & 1.00 & 1.00 & -- \\
		Rel.\ bottleneck, learned sim. & 1.00 & 0.00 & 0.00 & 0.00 & 0.00 & 0.00 & 0.00 & 1.00 & 0.00 & 1.00 & 1.00 & -- \\
		\bottomrule
	\end{tabular}
	\caption{Interchange accuracy along the difference of the role means at the embedding output (layer 0) and after each block, with covered sources. The column Pres. gives the preservation accuracy along the same direction at the layer with the highest interchange accuracy. The flip rate on covered prompts is given for steering after all blocks at once, as in \citet{li2026drives}, and for steering at the best single layer, the embedding output included. The last columns give the fraction of covered and of reversed prompts whose output steering after all blocks leaves unchanged. The networks have six layers, width 512 and $b=0$ unless stated, and the relational bottlenecks have $V=1000$.}
	\label{tab:layers}
\end{table*}

\subsection{Experiment 2}

Table~\ref{tab:exp2a} lists the accuracy on the three reversed types for the three models of part A. For the fixed program with labels as concepts the means at $b=1$ are $0.85$, $0.32$ and $0.49$ on the fully reversed type, and single seeds range from $0.00$ to $1.00$. Its accuracy on types whose two example tokens share a class is $0.50$ at every $V$. Table~\ref{tab:exp2code} adds the interventions for the plain transformer. With growing bias the interchange with reversed sources and the strict flip rate on reversed prompts fall to zero, while the interchange and the flip rate on covered prompts stay at $0.83$ or above. At $b=1$ the distance to the example lookup is $0.30$, $0.22$ and $0.08$ for the three vocabulary sizes, and the query-reversed accuracy is $0.01$, $0.04$ and $0.67$ where this lookup has one. The fraction of query-reversed prompts that are answered with a token outside the prompt is $0.90$, $0.87$ and $0.30$. No class-based predictor gives such an answer (Lemma~\ref{lem:selector}), so the second step of these networks lies outside the family of Theorem~\ref{thm:coverage}. On example-reversed prompts the output is the query token that the example lookup selects in at least $0.99$ of the cases.

\begin{table*}[t]
	\centering
	\small
	\setlength{\tabcolsep}{2.7pt}
	\begin{tabular}{@{}llccccccccccccccc@{}}
		\toprule
		& & \multicolumn{5}{c}{Fully reversed} & \multicolumn{5}{c}{Example reversed} & \multicolumn{5}{c}{Query reversed} \\
		\cmidrule(lr){3-7}\cmidrule(lr){8-12}\cmidrule(l){13-17}
		Model & $V$ & 0.25 & 0.5 & 0.75 & 0.9 & 1 & 0.25 & 0.5 & 0.75 & 0.9 & 1 & 0.25 & 0.5 & 0.75 & 0.9 & 1 \\
		\midrule
		Plain transformer & $100$ & 0.17 & 0.35 & 0.12 & 0.08 & 0.06 & 0.46 & 0.43 & 0.06 & 0.01 & 0.00 & 0.53 & 0.44 & 0.23 & 0.03 & 0.01 \\
		& $10^3$ & 0.99 & 0.90 & 0.73 & 0.35 & 0.02 & 0.99 & 0.90 & 0.80 & 0.44 & 0.00 & 1.00 & 0.99 & 0.89 & 0.66 & 0.04 \\
		& $10^4$ & 1.00 & 1.00 & 0.95 & 0.58 & 0.00 & 1.00 & 0.99 & 0.97 & 0.62 & 0.00 & 1.00 & 1.00 & 1.00 & 0.99 & 0.67 \\
		\midrule
		Fixed program, role & $100$ & 1.00 & 0.92 & 0.40 & 0.01 & 0.00 & 1.00 & 0.94 & 0.41 & 0.01 & 0.00 & 1.00 & 1.00 & 1.00 & 1.00 & 1.00 \\
		& $10^3$ & 1.00 & 1.00 & 0.59 & 0.22 & 0.00 & 1.00 & 1.00 & 0.57 & 0.23 & 0.00 & 1.00 & 1.00 & 1.00 & 1.00 & 1.00 \\
		& $10^4$ & 1.00 & 1.00 & 0.99 & 0.72 & 0.00 & 1.00 & 1.00 & 0.99 & 0.71 & 0.00 & 1.00 & 1.00 & 1.00 & 1.00 & 1.00 \\
		\midrule
		Fixed program, labels & $100$ & 0.94 & 0.93 & 0.52 & 0.03 & 0.85 & 0.94 & 0.94 & 0.52 & 0.03 & 0.84 & 1.00 & 1.00 & 1.00 & 1.00 & 1.00 \\
		& $10^3$ & 1.00 & 0.93 & 0.89 & 0.67 & 0.32 & 1.00 & 0.95 & 0.88 & 0.67 & 0.33 & 1.00 & 1.00 & 1.00 & 1.00 & 1.00 \\
		& $10^4$ & 1.00 & 1.00 & 0.92 & 0.78 & 0.49 & 0.99 & 1.00 & 0.91 & 0.78 & 0.49 & 1.00 & 1.00 & 1.00 & 1.00 & 1.00 \\
		\bottomrule
	\end{tabular}
	\caption{Experiment 2, part A. Accuracy on the fully reversed, example-reversed and query-reversed types for each role-token bias $b$. Accuracy on covered types is $1.00$ in every cell.}
	\label{tab:exp2a}
\end{table*}

\begin{table*}[t]
	\centering
	\small
	\setlength{\tabcolsep}{5pt}
	\begin{tabular}{@{}lllccccccccc@{}}
		\toprule
		& & & \multicolumn{2}{c}{Distance} & \multicolumn{2}{c}{Interchange} & \multicolumn{3}{c}{Flip rate} & \multicolumn{2}{c}{Outside} \\
		\cmidrule(lr){4-5}\cmidrule(lr){6-7}\cmidrule(lr){8-10}\cmidrule(l){11-12}
		$V$ & $b$ & Closest & Int. & Ex. & cov. & rev. & cov. & rev. & str. & QR & FR \\
		\midrule
		$100$ & 0 & Int. 3 & 0.00 & 0.00 & 0.96 & -- & 0.89 & -- & -- & -- & -- \\
		& 0.25 & Int. 1, Ex. 2 & 0.30 & 0.24 & 0.95 & 0.90 & 0.91 & 0.86 & 0.75 & 0.37 & 0.61 \\
		& 0.5 & Ex. 3 & 0.38 & 0.19 & 1.00 & 0.75 & 1.00 & 0.80 & 0.47 & 0.48 & 0.23 \\
		& 0.75 & Ex. 3 & 0.48 & 0.19 & 1.00 & 0.40 & 1.00 & 0.50 & 0.09 & 0.66 & 0.59 \\
		& 0.9 & Ex. 3 & 0.54 & 0.23 & 0.98 & 0.18 & 0.98 & 0.20 & 0.00 & 0.87 & 0.79 \\
		& 1 & Ex. 3 & 0.69 & 0.30 & 1.00 & 0.00 & 0.83 & 0.02 & 0.00 & 0.90 & 0.88 \\
		\midrule
		$10^3$ & 0 & Int. 3 & 0.00 & 0.00 & 1.00 & -- & 1.00 & -- & -- & -- & -- \\
		& 0.25 & Int. 3 & 0.00 & 0.33 & 1.00 & 1.00 & 1.00 & 1.00 & 1.00 & 0.00 & 0.00 \\
		& 0.5 & Int. 3 & 0.04 & 0.30 & 1.00 & 0.97 & 1.00 & 1.00 & 0.96 & 0.01 & 0.01 \\
		& 0.75 & Int. 3 & 0.12 & 0.28 & 1.00 & 0.85 & 1.00 & 0.91 & 0.72 & 0.08 & 0.05 \\
		& 0.9 & Ex. 3 & 0.30 & 0.17 & 1.00 & 0.52 & 1.00 & 0.74 & 0.25 & 0.27 & 0.19 \\
		& 1 & Ex. 3 & 0.71 & 0.22 & 1.00 & 0.00 & 1.00 & 0.04 & 0.00 & 0.87 & 0.89 \\
		\midrule
		$10^4$ & 0 & Int. 3 & 0.00 & 0.00 & 1.00 & -- & 1.00 & -- & -- & -- & -- \\
		& 0.25 & Int. 3 & 0.00 & 0.33 & 1.00 & 1.00 & 1.00 & 1.00 & 1.00 & 0.00 & 0.00 \\
		& 0.5 & Int. 3 & 0.00 & 0.33 & 1.00 & 1.00 & 1.00 & 1.00 & 1.00 & 0.00 & 0.00 \\
		& 0.75 & Int. 3 & 0.01 & 0.33 & 1.00 & 0.98 & 1.00 & 1.00 & 0.98 & 0.00 & 0.00 \\
		& 0.9 & Int. 3 & 0.10 & 0.24 & 1.00 & 0.67 & 1.00 & 0.98 & 0.66 & 0.01 & 0.02 \\
		& 1 & Ex. 3 & 0.58 & 0.08 & 1.00 & 0.00 & 1.00 & 0.65 & 0.00 & 0.30 & 0.32 \\
		\bottomrule
	\end{tabular}
	\caption{Experiment 2, part A, plain transformer. Number of seeds whose closest named predictor is the intended predictor (Int.) or the example lookup (Ex.), the distance to each of the two as a mean over seeds, interchange accuracy along the role means with covered and with reversed sources, the flip rate of Li and Webb on covered and on reversed prompts with the strict flip rate on reversed prompts (str.), and the fraction of query-reversed and of fully reversed prompts that are answered with a token outside the prompt.}
	\label{tab:exp2code}
\end{table*}

\begin{figure}[t]
	\centering
	\includegraphics[width=0.6\columnwidth]{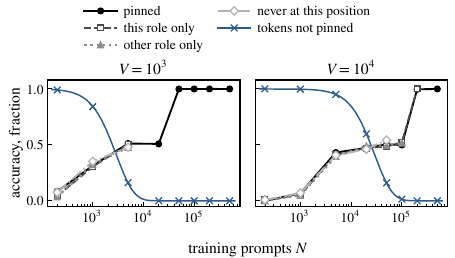}
	\caption{Experiment 2, part B. Accuracy on fresh prompts by exposure of the third token as a function of the number $N$ of training prompts. The crosses give the observed fraction of tokens that are not pinned and the line gives Proposition~\ref{prop:exposure}(b).}
	\label{fig:finite}
\end{figure}

Part B trains a plain transformer under unbiased conditions ($b=0$), with a fixed training set of $N$ distinct prompts, $N$ ranging from $200$ to $5\cdot 10^5$, and $V$ taking values of $1000$ and $10^4$. Test prompts are grouped based on two factors, the exposure of the third word in the training set and the exposure of the example pair in the training set. The fraction of unpinned words is at most $0.005$ different from the value calculated by Proposition~\ref{prop:exposure}(b). The accuracy on new prompts jumps from $0.52$ or lower to $1.00$ near the bound given in part (c). Under both $V$ conditions, accuracy only reaches $1.00$ after almost every word is pinned (Table~\ref{tab:finite}), at which point the training set has excluded the token lookup (Proposition~\ref{prop:exposure}(a)). The reverse is not true. When $V=1000$ and $N=2\cdot10^4$, the proportion of unpinned words is already $0.000$, but the accuracy is still $0.50$. The bound in part (c) indicates when the data excludes the token lookup, but not when the network learns to read patterns. Before the jump, i.e., when $N$ is not large enough, the exposure of the third word and the example pair in training has no impact on accuracy (Figure~\ref{fig:finite}). If the network recalls roles by word, the group where the third word appeared in training only in its current role will have clearly higher accuracy. If the network recalls examples, the group where the example pair appeared in training will have clearly higher accuracy. Neither of these groups is higher, so the network uses neither lookup on new prompts.

Figure~\ref{fig:finite} and Table~\ref{tab:finite} give part B. The bound of Proposition~\ref{prop:exposure}(c) is $2.1\cdot 10^4$ prompts for $V=1000$ and $2.6\cdot 10^5$ for $V=10^4$ at $\delta=0.05$. Below the jump the four groups of exposure differ by at most $0.06$. At $V=1000$ and $N=5000$ accuracy is $0.51$ for pinned tokens, $0.51$ and $0.48$ for tokens seen in one role, $0.48$ for tokens never seen at this position, and $0.53$ and $0.51$ for pairs inside and outside the training set. Test prompts whose entire example also appears in the training set, with the tokens in the same order, are at chance as well. Counted over the three seeds at $V=1000$, $17$ out of $34$ such prompts are answered correctly when $N=5000$, and $67$ out of $123$ when $N=2\cdot10^4$. The flip rate of \citet{li2026drives} is $0.48$ at $N=5000$, because a network at chance already gives the answer of the other rule on half of the prompts, and the strict flip rate is $0.00$. With the jump in accuracy the strict flip rate rises to $1.00$ and $0.99$.

\begin{table*}[t]
	\centering
	\small
	\setlength{\tabcolsep}{4pt}
	\begin{tabular}{@{}llcccccccccccc@{}}
		\toprule
		& & & \multicolumn{2}{c}{Not pinned} & \multicolumn{4}{c}{Accuracy by exposure of the third token} & \multicolumn{3}{c}{Example pair} & \multicolumn{2}{c}{Flip rate} \\
		\cmidrule(lr){4-5}\cmidrule(lr){6-9}\cmidrule(lr){10-12}\cmidrule(l){13-14}
		$V$ & $N$ & Acc. & obs. & Prop.~\ref{prop:exposure} & pinned & this role & other role & never & share & in & out & LW & str. \\
		\midrule
		$10^3$ & $200$ & 0.06 & 0.991 & 0.991 & 0.08 & 0.05 & 0.04 & 0.08 & 0.000 & -- & -- & 0.06 & 0.00 \\
		& $10^3$ & 0.36 & 0.841 & 0.845 & 0.31 & 0.30 & 0.32 & 0.35 & 0.002 & -- & -- & 0.32 & 0.00 \\
		& $5\cdot10^3$ & 0.51 & 0.162 & 0.157 & 0.51 & 0.51 & 0.48 & 0.48 & 0.010 & 0.53 & 0.51 & 0.48 & 0.00 \\
		& $2\cdot10^4$ & 0.50 & 0.000 & 0.000 & 0.51 & -- & -- & -- & 0.039 & 0.50 & 0.51 & 0.50 & 0.01 \\
		& $5\cdot10^4$ & 1.00 & 0.000 & 0.000 & 1.00 & -- & -- & -- & 0.095 & 1.00 & 1.00 & 1.00 & 1.00 \\
		& $10^5$ & 1.00 & 0.000 & 0.000 & 1.00 & -- & -- & -- & 0.180 & 1.00 & 1.00 & 1.00 & 1.00 \\
		& $2\cdot10^5$ & 1.00 & 0.000 & 0.000 & 1.00 & -- & -- & -- & 0.323 & 1.00 & 1.00 & 1.00 & 1.00 \\
		& $5\cdot10^5$ & 1.00 & 0.000 & 0.000 & 1.00 & -- & -- & -- & 0.604 & 1.00 & 1.00 & 1.00 & 1.00 \\
		\midrule
		$10^4$ & $200$ & 0.01 & 1.000 & 1.000 & 0.00 & 0.01 & 0.00 & 0.01 & 0.000 & -- & -- & 0.01 & 0.00 \\
		& $10^3$ & 0.08 & 0.997 & 0.998 & 0.07 & 0.06 & 0.05 & 0.07 & 0.000 & -- & -- & 0.07 & 0.00 \\
		& $5\cdot10^3$ & 0.40 & 0.951 & 0.951 & 0.43 & 0.41 & 0.40 & 0.41 & 0.000 & -- & -- & 0.43 & 0.00 \\
		& $2\cdot10^4$ & 0.47 & 0.599 & 0.600 & 0.47 & 0.47 & 0.49 & 0.46 & 0.000 & -- & -- & 0.48 & 0.00 \\
		& $5\cdot10^4$ & 0.52 & 0.161 & 0.157 & 0.50 & 0.49 & 0.50 & 0.54 & 0.001 & -- & -- & 0.49 & 0.00 \\
		& $10^5$ & 0.50 & 0.015 & 0.013 & 0.50 & 0.52 & 0.52 & -- & 0.002 & -- & -- & 0.51 & 0.00 \\
		& $2\cdot10^5$ & 1.00 & 0.000 & 0.000 & 1.00 & 1.00 & -- & -- & 0.004 & -- & -- & 1.00 & 0.99 \\
		& $5\cdot10^5$ & 1.00 & 0.000 & 0.000 & 1.00 & -- & -- & -- & 0.010 & 1.00 & 1.00 & 1.00 & 1.00 \\
		\bottomrule
	\end{tabular}
	\caption{Experiment 2, part B. Accuracy on fresh prompts, the fraction of tokens that are not pinned as observed and by Proposition~\ref{prop:exposure}(b), accuracy by exposure of the third token, the share of test prompts whose example pair occurs in the training set with the accuracy for pairs inside and outside it, and the flip rate of Li and Webb (LW) and the strict flip rate (str.). A dash marks a group without test prompts, and accuracy by pair is given where the share is at least $0.005$.}
	\label{tab:finite}
\end{table*}

\begin{figure*}[t]
	\centering
	\includegraphics[width=\textwidth]{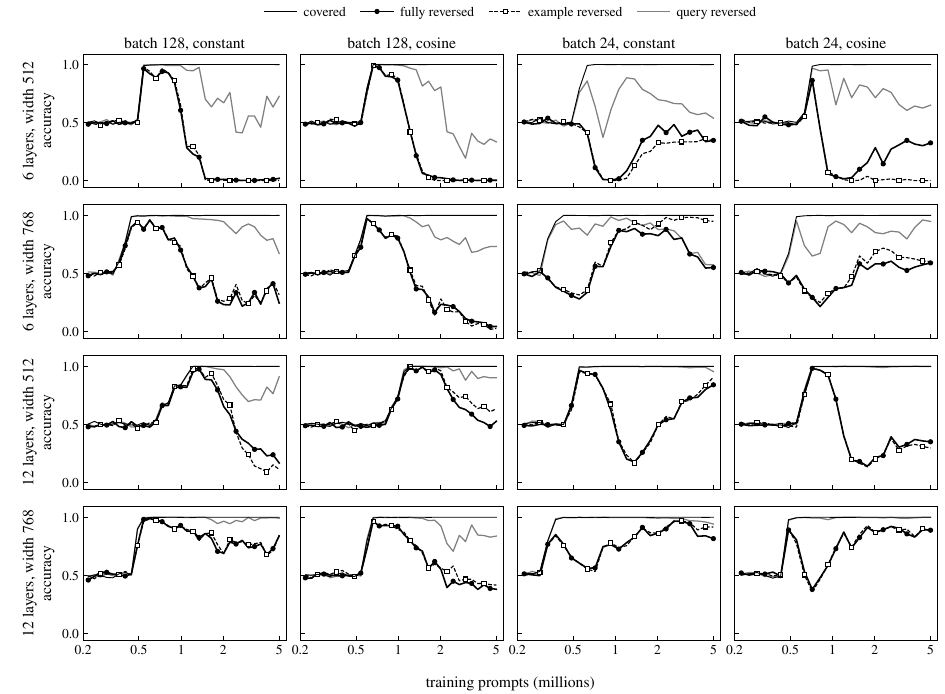}
	\caption{Experiment 2, part C. Accuracy by prompt type during training at $V=10^4$ and $b=1$ in the sixteen cells, as a mean over three seeds. The panel at the lower right is the setting of \citet{li2026drives}.}
	\label{fig:dynamics}
\end{figure*}

Table~\ref{tab:dynamics} and Figure~\ref{fig:dynamics} present the 16 cells of part C. When only the network depth is increased to 12 layers or only the width is increased to 768, the network ends up closest to the intended predictor in 6 out of 12 runs in each case. The batch size matters as much. The network ends up closest to the intended predictor in 16 out of 24 runs with a batch size of 24 and in 7 out of 24 runs with a batch size of 128. Therefore, the results cannot be attributed to the number of layers, the width or the batch size alone. Averaged over the other factors, the final accuracy on the fully reversed prompts is $0.27$ with six layers and $0.60$ with twelve layers, $0.32$ with a width of 512 and $0.54$ with a width of 768, $0.28$ with a batch size of 128 and $0.59$ with a batch size of 24, and $0.48$ with the constant rate and $0.39$ with the cosine decay. The interchange accuracy with reversed sources is at most $0.35$ with six layers and a width of 512, between $0.40$ and $0.90$ with twelve layers and a width of 768, and between $0.04$ and $0.95$ with the other two sizes.  With six layers, a layer width of 512, a batch size of 24, and cosine decay, the accuracy on fully reversed prompts drops to $0.01$ and ends at $0.33$, while the accuracy on example-reversed prompts ends at $0.00$. A network capable of reading the pattern responds correctly to both types of prompts. Therefore, these six-layer networks respond to one-third of the fully reversed prompts in the same way as the double lookup. The final accuracies for the three reversed types are $0.33$, $0.00$, and $0.65$, respectively, which are close to a mixture of two parts example lookup and one part double lookup (see Table~\ref{tab:named}).

\begin{table*}[t]
	\centering
	\small
	\setlength{\tabcolsep}{3.6pt}
	\begin{tabular}{@{}llllcccccccccccc@{}}
		\toprule
		& & & & \multicolumn{5}{c}{First checkpoint with accuracy $0.95$} & Lowest & \multicolumn{6}{c}{End of training} \\
		\cmidrule(lr){5-9}\cmidrule(lr){10-10}\cmidrule(l){11-16}
		Layers & Width & Batch & Rate & Prompts & FR & ER & QR & Int. & FR & FR & ER & QR & Int. & Rev. & Flip \\
		\midrule
		6 & 512 & 128 & constant & $5.4\cdot10^5$ & 0.96 & 0.98 & 1.00 & 3 & 0.00 & 0.02 & 0.00 & 0.73 & 0 & 0.00 & 1.00 \\
		6 & 512 & 128 & cosine & $6.4\cdot10^5$ & 0.97 & 0.97 & 0.99 & 3 & 0.00 & 0.00 & 0.00 & 0.33 & 0 & 0.00 & 1.00 \\
		6 & 512 & 24 & constant & $6.0\cdot10^5$ & 0.47 & 0.47 & 0.84 & 2 & 0.01 & 0.35 & 0.34 & 0.54 & 1 & 0.35 & 1.00 \\
		6 & 512 & 24 & cosine & $7.2\cdot10^5$ & 0.86 & 0.88 & 0.97 & 3 & 0.01 & 0.33 & 0.00 & 0.65 & 0 & 0.00 & 1.00 \\
		\midrule
		6 & 768 & 128 & constant & $4.3\cdot10^5$ & 0.90 & 0.89 & 0.99 & 3 & 0.16 & 0.25 & 0.32 & 0.67 & 1 & 0.32 & 1.00 \\
		6 & 768 & 128 & cosine & $5.6\cdot10^5$ & 0.97 & 0.97 & 1.00 & 3 & 0.04 & 0.04 & 0.03 & 0.73 & 0 & 0.04 & 1.00 \\
		6 & 768 & 24 & constant & $3.6\cdot10^5$ & 0.47 & 0.49 & 0.97 & 1 & 0.23 & 0.55 & 0.95 & 0.57 & 3 & 0.95 & 1.00 \\
		6 & 768 & 24 & cosine & $5.3\cdot10^5$ & 0.52 & 0.51 & 0.96 & 1 & 0.04 & 0.59 & 0.60 & 0.95 & 2 & 0.60 & 1.00 \\
		\midrule
		12 & 512 & 128 & constant & $9.5\cdot10^5$ & 0.97 & 0.98 & 1.00 & 3 & 0.16 & 0.17 & 0.11 & 0.91 & 0 & 0.14 & 1.00 \\
		12 & 512 & 128 & cosine & $1.1\cdot10^6$ & 0.96 & 0.97 & 0.99 & 3 & 0.47 & 0.53 & 0.64 & 0.90 & 2 & 0.56 & 1.00 \\
		12 & 512 & 24 & constant & $5.3\cdot10^5$ & 0.95 & 0.94 & 0.98 & 3 & 0.15 & 0.84 & 0.91 & 0.96 & 3 & 0.88 & 1.00 \\
		12 & 512 & 24 & cosine & $6.9\cdot10^5$ & 0.98 & 0.96 & 0.99 & 3 & 0.11 & 0.35 & 0.30 & 1.00 & 1 & 0.33 & 1.00 \\
		\midrule
		12 & 768 & 128 & constant & $5.1\cdot10^5$ & 0.86 & 0.86 & 0.98 & 3 & 0.56 & 0.84 & 0.85 & 0.99 & 3 & 0.83 & 1.00 \\
		12 & 768 & 128 & cosine & $6.4\cdot10^5$ & 0.94 & 0.95 & 0.99 & 3 & 0.28 & 0.38 & 0.42 & 0.84 & 1 & 0.40 & 1.00 \\
		12 & 768 & 24 & constant & $3.6\cdot10^5$ & 0.88 & 0.87 & 0.98 & 3 & 0.48 & 0.82 & 0.92 & 0.94 & 3 & 0.90 & 1.00 \\
		12 & 768 & 24 & cosine & $4.9\cdot10^5$ & 0.89 & 0.90 & 0.97 & 3 & 0.34 & 0.89 & 0.88 & 1.00 & 3 & 0.90 & 1.00 \\
		\bottomrule
	\end{tabular}
	\caption{Experiment 2, part C ($V=10^4$, $b=1$, five million training prompts). Accuracy on the fully reversed (FR), example-reversed (ER) and query-reversed (QR) types at the first checkpoint with accuracy $0.95$ on fresh prompts and at the end of training, the number of training prompts at the first of these checkpoints, the number of seeds out of three whose closest named predictor is the intended predictor (Int.), where every other seed is closest to the example lookup, and the mean over seeds of the lowest fully reversed accuracy after the first of these checkpoints. The last columns give the interchange accuracy along the role means with reversed sources (Rev.) and the flip rate on covered prompts at the end. The last row is the setting of \citet{li2026drives}.}
	\label{tab:dynamics}
\end{table*}

Table~\ref{tab:drive} presents the results of the intervention runs for part D. With the input and output embeddings separated, all 24 runs of both sizes are closest to the example lookup. With the input embeddings also frozen, all 24 runs are closest to the intended predictor and achieve an accuracy of at least $0.85$ on example-reversed prompts. Capping the loss also reduces the number of runs closest to the example lookup. With 6 layers and a width of 512, this number decreases from 5 out of 6 runs to a maximum of 1 with a batch size of 24, while with a batch size of 128, it remains at 6 out of 6 runs. With 12 layers and a width of 768, this number decreases from 2 out of 12 runs to 0. Therefore, the loss that remains after a correct answer also drives the switch.

Table~\ref{tab:long} presents the results for the long runs. When the accuracy of a run on example-reversed prompts falls below $0.5$ and stays below it, the run switches at the first such checkpoint. Ultimately, the 12 runs across the four sizes achieve a maximum accuracy of $0.11$ on example-reversed prompts, with at least $0.89$ of the answers being the word selected by the example lookup. Accuracy on query-reversed prompts also decreases with training. For the 12-layer networks of width 768, $0.94$ to $0.98$ of the answers are words outside the prompt. Networks with smaller vocabularies in part A perform similarly, and no class-based predictor can provide such answers. Therefore, the first step of the network becomes the example lookup, and the second step does not match any class-based predictor. Steering at the best single layer still flips every answer, while steering at all layers results in a flip rate between $0.48$ and $1.00$. The ability to read patterns is still present at the switch. After erasing the role direction from the embedding of the third word, the accuracy on example-reversed prompts recovers on average from $0.35$ to $0.83$, while the accuracy remains at $0.35$ after erasing a random direction. Removing only the gradients on the input side does not prevent the switch in the 6-layer network of width 512, but the number of prompts required for the switch increases to between $2.8\cdot10^7$ and $1.0\cdot10^8$. At this point, the interchange accuracy along the role means at the embedding output is $0.00$, so the role is no longer stored along this shared direction. Removing only the gradients on the output side does not change the time of the switch.

\begin{table}[t]
	\centering
	\small
	\begin{tabular}{@{}lcccc@{}}
		\toprule
		& \multicolumn{2}{c}{6 layers, width 512} & \multicolumn{2}{c}{12 layers, width 768} \\
		\cmidrule(lr){2-3}\cmidrule(l){4-5}
		Treatment & Batch 128 & Batch 24 & Batch 128 & Batch 24 \\
		\midrule
		Plain training & 6 & 5 & 2 & 0 \\
		Embeddings separated (control) & 6 & 6 & 6 & 6 \\
		Embeddings separated, input frozen & 0 & 0 & 0 & 0 \\
		Loss cap at $0.999$ & 6 & 1 & 0 & 0 \\
		Loss cap at $0.99$ & 6 & 0 & 0 & 0 \\
		Loss cap at $0.9$ & 6 & 0 & 0 & 0 \\
		\bottomrule
	\end{tabular}
	\caption{Experiment 2, part D, intervention runs ($V=10^4$, $b=1$, five million training prompts). Number of runs out of six whose closest named predictor at the end of training is the example lookup, where every other run is closest to the intended predictor. The six runs of a cell are three seeds with the constant and three seeds with the cosine learning rate. The row of plain training gives the runs of part C.}
	\label{tab:drive}
\end{table}

\begin{table}[t]
	\centering
	\small
	\setlength{\tabcolsep}{4pt}
	\begin{tabular}{@{}lllcccccccccccc@{}}
		\toprule
		& & & \multicolumn{2}{c}{Prompts (millions)} & \multicolumn{4}{c}{End of training} & \multicolumn{2}{c}{Flip rate} & \multicolumn{3}{c}{ER at the switch} \\
		\cmidrule(lr){4-5}\cmidrule(lr){6-9}\cmidrule(lr){10-11}\cmidrule(l){12-14}
		Layers & Width & Gradient removed & Switch & End & FR & ER & QR & Out. & all & one & clean & erased & random \\
		\midrule
		6 & 512 & none & 1.1, 1.1, 1.1 & 5.8--9.7 & 0.04 & 0.00 & 0.65 & 0.29 & 1.00 & 1.00 & 0.27 & 0.85 & 0.27 \\
		6 & 768 & none & 15, 4.9, 1.2 & 71--240 & 0.04 & 0.00 & 0.18 & 0.78 & 1.00 & 1.00 & 0.35 & 0.89 & 0.36 \\
		12 & 512 & none & 2.0, 13, 11 & 101--340 & 0.06 & 0.04 & 0.52 & 0.46 & 0.78 & 1.00 & 0.39 & 0.70 & 0.39 \\
		12 & 768 & none & 33, 21, 25 & 524--1143 & 0.00 & 0.00 & 0.04 & 0.96 & 0.66 & 1.00 & 0.38 & 0.90 & 0.38 \\
		\midrule
		6 & 512 & input side & 101, 46, 28 & 809--1483 & 0.12 & 0.01 & 0.00 & 0.89 & 1.00 & 1.00 & 0.31 & 0.37 & 0.31 \\
		6 & 512 & output side & 1.1, 1.1, 1.1 & 6.3--8.9 & 0.04 & 0.00 & 0.89 & 0.06 & 1.00 & 1.00 & 0.41 & 0.79 & 0.41 \\
		\bottomrule
	\end{tabular}
	\caption{Experiment 2, part D, long runs ($V=10^4$, $b=1$, batch size 128, constant learning rate). The column Switch gives, for each of the three seeds, the number of training prompts at the first checkpoint from which the accuracy on example-reversed prompts stays below $0.5$, and the column End gives the range over the seeds of the number of prompts at which a run stops. All other columns are means over the seeds. At the end of training, they give the accuracy on the fully reversed (FR), example-reversed (ER) and query-reversed (QR) types, the fraction of query-reversed prompts that are answered with a token outside the prompt (Out.), and the flip rate on covered prompts with steering at all layers (all) and at the best single layer (one). At the switch, they give the accuracy on example-reversed prompts without an edit (clean), after the role direction is erased at the embedding output of the third word (erased), and after a random direction is erased (random). At the end of training, all 18 runs are closest to the example lookup.}
	\label{tab:long}
\end{table}

\subsection{Experiment 3}

\begin{figure}[t]
	\centering
	\includegraphics[width=0.55\columnwidth]{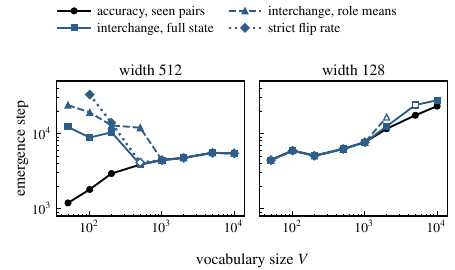}
	\caption{Experiment 3, part A. Emergence step as a function of vocabulary size. An open marker means that the measure emerges in two seeds of three, and a missing marker in fewer.}
	\label{fig:emergence}
\end{figure}

Part B fixes the rule length at five, using two, four, and ten rules, with the last being a rule set from \citet{li2026drives}, where $V$ takes values of $50$, $100$, and $500$. Part C replaces the transformer with a multilayer perceptron from \citet{li2026drives}, and also with a relational bottleneck, using exact equality once and learned similarity once, with $V$ taking values of $100$, $1000$, and $10^4$. The flip rates for ten rules are $0.92$ and $0.54$ at $V=50$ and $V=100$, respectively, while the flip rates for two and four rules are $0.00$ at these two $V$ values. Since accuracy on held-out pairs is $0.97$ or more here, the networks with two and four rules also read the pattern, just without this code. The multilayer perceptron achieves a flip rate of $0.92$ or higher, and like the plain transformers here, its accuracy is at most $0.52$ on unseen tokens. This is consistent with Theorem~\ref{thm:coverage}, which states that prompts containing unseen tokens are never covered. Whether a network generalizes to them depends on its inductive bias. Both relational bottlenecks achieve $1.00$ on unseen tokens, with a flip rate of $0.00$, because they read the role before the steering takes effect. Tables~\ref{tab:emergence} and~\ref{tab:emergence2} give the emergence steps and the final values of all settings. The exponents of the emergence step of accuracy, fitted with one point per run, are $0.31$, $0.41$, $0.27$ and $0.36$ for the widths $128$, $256$, $512$ and $768$ (Figure~\ref{fig:emergence}). Accuracy on held-out pairs is $0.97$ or more in every setting of part B. For $V=50$ and $V=100$ at width $512$ the accuracies on seen and on held-out pairs emerge at steps $1193$ and $1804$, where the interchange of the full state is $0.50$ and $0.52$. At width $128$ and $V\geq 5000$ the interchange of the full state ends at $0.92$ or above while the interchange in a searched subspace of dimension eight ends at $0.62$ or below, which is the profile of network (b) in Proposition~\ref{prop:measure}. At $V=50$ the interchange along the role means emerges together with accuracy at width $128$ (step $4437$), after it at widths $512$ and $768$ (steps $23{,}854$ and $7293$ against $1193$), and not within $40{,}000$ steps at width $256$.

\begin{figure}[t]
	\centering
	\includegraphics[width=0.6\columnwidth]{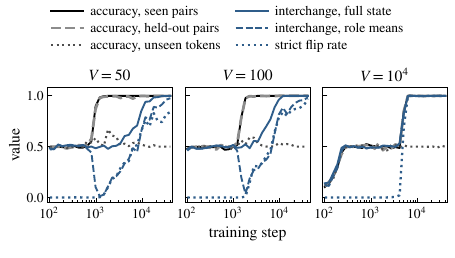}
	\caption{Experiment 3. Time courses of the measures of meaning and of the code at width 512.}
	\label{fig:timecourse}
\end{figure}

\begin{table*}[t]
	\centering
	\footnotesize
	\setlength{\tabcolsep}{4pt}
	\begin{tabular}{@{}llcccccccccccc@{}}
		\toprule
		& & \multicolumn{5}{c}{Emergence step} & \multicolumn{7}{c}{End of training} \\
		\cmidrule(lr){3-7}\cmidrule(l){8-14}
		Width & $V$ & Seen & Held & Full & Means & Flip & Held & Uns. & Full & Means & S8 & all & one \\
		\midrule
		128 & $50$ & 4437 & 4437 & 4437 & 4437 & 4437 & 1.00 & 0.50 & 1.00 & 1.00 & 1.00 & 1.00 & 1.00 \\
		& $100$ & 5932 & 5932 & 5932 & 5932 & 5932 & 1.00 & 0.45 & 1.00 & 1.00 & 1.00 & 1.00 & 1.00 \\
		& $200$ & 5068 & 5068 & 5068 & 5068 & 5068 & 1.00 & 0.13 & 1.00 & 1.00 & 1.00 & 1.00 & 0.97 \\
		& $500$ & 6231 & 6231 & 6231 & 6231 & 6231 & 1.00 & 0.37 & 1.00 & 1.00 & 1.00 & 1.00 & 0.99 \\
		& $10^3$ & 7660 & 7660 & 7660 & 7660 & 7660 & 1.00 & 0.33 & 0.99 & 0.99 & 0.90 & 1.00 & 0.98 \\
		& $2\cdot10^3$ & 11580 & 11580 & 12466 & 16551$^{2}$ & 11580$^{1}$ & 1.00 & 0.42 & 0.98 & 0.83 & 0.86 & 0.80 & 0.84 \\
		& $5\cdot10^3$ & 17505 & 18844 & 23992$^{2}$ & -- & 26461$^{1}$ & 1.00 & 0.50 & 0.92 & 0.54 & 0.62 & 0.71 & 0.59 \\
		& $10^4$ & 23168 & 23168 & 27681 & -- & -- & 1.00 & 0.50 & 0.98 & 0.51 & 0.60 & 0.55 & 0.54 \\
		\midrule
		256 & $50$ & 1579 & 1830 & -- & -- & -- & 0.94 & 0.50 & 0.49 & 0.04 & 0.11 & 0.08 & 0.06 \\
		& $100$ & 2766 & 2766 & 3352$^{1}$ & 3352$^{1}$ & 3352$^{1}$ & 1.00 & 0.50 & 0.74 & 0.65 & 0.70 & 0.67 & 0.67 \\
		& $200$ & 4122 & 3865 & 3865 & 3865 & 3865 & 1.00 & 0.48 & 1.00 & 1.00 & 1.00 & 1.00 & 1.00 \\
		& $500$ & 4122 & 4122 & 4122 & 4122 & 4122 & 1.00 & 0.47 & 1.00 & 1.00 & 1.00 & 0.99 & 1.00 \\
		& $10^3$ & 5617 & 5617 & 5617 & 5617 & 5617 & 1.00 & 0.50 & 1.00 & 1.00 & 1.00 & 1.00 & 1.00 \\
		& $2\cdot10^3$ & 10465 & 10465 & 6946$^{2}$ & 6946$^{2}$ & 6946$^{2}$ & 1.00 & 0.44 & 0.83 & 0.76 & 0.71 & 0.79 & 0.76 \\
		& $5\cdot10^3$ & 11745 & 11745 & 9418$^{1}$ & 9418$^{1}$ & 19134 & 1.00 & 0.50 & 0.88 & 0.83 & 0.93 & 0.97 & 0.94 \\
		& $10^4$ & 18565 & 21053 & 12908$^{2}$ & 12908$^{2}$ & 11580$^{2}$ & 1.00 & 0.51 & 0.81 & 0.74 & 0.67 & 0.82 & 0.75 \\
		\midrule
		512 & $50$ & 1193 & 1193 & 12248 & 23854 & 32534$^{1}$ & 1.00 & 0.50 & 1.00 & 0.97 & 1.00 & 0.83 & 0.88 \\
		& $100$ & 1804 & 1804 & 8832 & 19134 & 32998 & 1.00 & 0.50 & 1.00 & 0.98 & 1.00 & 0.96 & 0.95 \\
		& $200$ & 2935 & 2935 & 10400 & 12829 & 13918 & 1.00 & 0.50 & 1.00 & 1.00 & 1.00 & 1.00 & 1.00 \\
		& $500$ & 3865 & 3865 & 3865 & 11955 & 4122$^{2}$ & 1.00 & 0.50 & 1.00 & 1.00 & 1.00 & 0.86 & 1.00 \\
		& $10^3$ & 4437 & 4437 & 4437 & 4437 & 4437 & 1.00 & 0.50 & 1.00 & 1.00 & 1.00 & 0.99 & 1.00 \\
		& $2\cdot10^3$ & 4753 & 4753 & 4753 & 4753 & 4753 & 1.00 & 0.50 & 1.00 & 1.00 & 1.00 & 1.00 & 1.00 \\
		& $5\cdot10^3$ & 5528 & 5528 & 5528 & 5528 & 5528 & 1.00 & 0.50 & 1.00 & 1.00 & 1.00 & 1.00 & 1.00 \\
		& $10^4$ & 5456 & 5456 & 5456 & 5456 & 5456 & 1.00 & 0.50 & 1.00 & 1.00 & 1.00 & 1.00 & 1.00 \\
		\midrule
		768 & $50$ & 1193 & 1193 & 5140 & 7293 & 29806 & 1.00 & 0.50 & 1.00 & 1.00 & 1.00 & 0.93 & 0.98 \\
		& $100$ & 1376 & 1376 & 4437 & 5456 & 14237$^{1}$ & 1.00 & 0.50 & 1.00 & 0.99 & 1.00 & 0.85 & 0.97 \\
		& $200$ & 1942 & 1942 & 5456 & 7770 & 7770 & 1.00 & 0.51 & 1.00 & 1.00 & 1.00 & 0.97 & 0.97 \\
		& $500$ & 2935 & 2935 & 2935 & 2935 & 2935 & 1.00 & 0.50 & 1.00 & 1.00 & 1.00 & 1.00 & 1.00 \\
		& $10^3$ & 5140 & 4753 & 5140 & 11580 & 5932 & 1.00 & 0.52 & 1.00 & 1.00 & 1.00 & 1.00 & 1.00 \\
		& $2\cdot10^3$ & 8490 & 8490 & 8490 & 12466 & 9797 & 1.00 & 0.39 & 1.00 & 1.00 & 1.00 & 1.00 & 1.00 \\
		& $5\cdot10^3$ & 6707 & 6707 & 6707 & 10683 & 7184 & 1.00 & 0.48 & 1.00 & 1.00 & 1.00 & 0.99 & 1.00 \\
		& $10^4$ & 5456 & 5456 & 5456 & 7293 & 6320 & 1.00 & 0.29 & 1.00 & 1.00 & 1.00 & 1.00 & 1.00 \\
		\bottomrule
	\end{tabular}
	\caption{Experiment 3, part A. Emergence step of the accuracy on seen and on held-out pairs, of the interchange of the full state and along the role means, and of the strict flip rate, as a mean over the seeds in which the measure emerges. A superscript gives the number of these seeds when it is below three, and a dash means none. The other columns give final values of the accuracy on held-out pairs (Held) and on unseen tokens (Uns.), of the interchange of the full state, along the role means and in a searched subspace of dimension eight (S8), and of the flip rate under steering after all blocks (all) and at the best single layer (one).}
	\label{tab:emergence}
\end{table*}

\begin{table*}[t]
	\centering
	\footnotesize
	\setlength{\tabcolsep}{4pt}
	\begin{tabular}{@{}llcccccccccccc@{}}
		\toprule
		& & \multicolumn{5}{c}{Emergence step} & \multicolumn{7}{c}{End of training} \\
		\cmidrule(lr){3-7}\cmidrule(l){8-14}
		Network & $V$ & Seen & Held & Full & Means & Flip & Held & Uns. & Full & Means & S8 & all & one \\
		\midrule
		Two rules, length five & $50$ & 1193 & 1193 & -- & -- & -- & 0.97 & 0.51 & 0.49 & 0.00 & 0.14 & 0.00 & 0.00 \\
		& $100$ & 1579 & 1579 & -- & -- & -- & 0.99 & 0.51 & 0.49 & 0.00 & 0.07 & 0.00 & 0.00 \\
		& $500$ & 17964 & 17964 & 40000$^{1}$ & -- & 40000$^{1}$ & 1.00 & 0.43 & 0.67 & 0.43 & 0.34 & 0.46 & 0.45 \\
		\midrule
		Four rules, length five & $50$ & 1193 & 1193 & -- & -- & -- & 0.98 & 0.51 & 0.51 & 0.00 & 0.12 & 0.00 & 0.00 \\
		& $100$ & 1579 & 1579 & -- & -- & -- & 1.00 & 0.52 & 0.49 & 0.00 & 0.08 & 0.00 & 0.00 \\
		& $500$ & 4437 & 4437 & 4122 & 4122 & 8373 & 1.00 & 0.50 & 1.00 & 1.00 & 1.00 & 1.00 & 1.00 \\
		\midrule
		Ten rules, length five & $50$ & 5568 & 5568 & 3643$^{2}$ & 3643$^{2}$ & 3643$^{2}$ & 1.00 & 0.50 & 0.87 & 0.87 & 0.80 & 0.92 & 0.87 \\
		& $100$ & 8832 & 8832 & -- & -- & -- & 1.00 & 0.51 & 0.62 & 0.50 & 0.47 & 0.54 & 0.40 \\
		& $500$ & 4753 & 4753 & -- & -- & -- & 1.00 & 0.46 & 0.82 & 0.71 & 0.84 & 0.86 & 0.79 \\
		\midrule
		Multilayer perceptron & $100$ & 2557 & 2388 & -- & 2557 & 2557 & 1.00 & 0.51 & -- & 1.00 & 1.00 & 0.99 & 1.00 \\
		& $10^3$ & 6231 & 6231 & -- & 6231 & 6231 & 1.00 & 0.47 & -- & 1.00 & 1.00 & 0.99 & 1.00 \\
		& $10^4$ & 9418 & 9418 & -- & 9418 & 9418$^{2}$ & 1.00 & 0.48 & -- & 1.00 & 1.00 & 0.92 & 1.00 \\
		\midrule
		Rel.\ bottleneck, exact & $100$ & 100 & 100 & 100 & 100 & -- & 1.00 & 1.00 & 1.00 & 1.00 & 1.00 & 0.00 & 1.00 \\
		& $10^3$ & 100 & 100 & 100 & 100 & -- & 1.00 & 1.00 & 1.00 & 1.00 & 1.00 & 0.00 & 1.00 \\
		& $10^4$ & 100 & 100 & 100 & 100 & -- & 1.00 & 1.00 & 1.00 & 1.00 & 1.00 & 0.00 & 1.00 \\
		\midrule
		Rel.\ bottleneck, learned & $100$ & 100 & 100 & 100 & 100 & -- & 1.00 & 1.00 & 1.00 & 1.00 & 1.00 & 0.00 & 1.00 \\
		& $10^3$ & 100 & 100 & 100 & 100 & -- & 1.00 & 1.00 & 1.00 & 1.00 & 1.00 & 0.00 & 1.00 \\
		& $10^4$ & 100 & 100 & 100 & 100 & -- & 1.00 & 1.00 & 1.00 & 1.00 & 1.00 & 0.00 & 1.00 \\
		\bottomrule
	\end{tabular}
	\caption{Experiment 3, parts B and C. Columns as in Table~\ref{tab:emergence}. The relational bottleneck uses exact equality or learned similarities. The site of the multilayer perceptron is its whole hidden vector, and the interchange of the full state is not reported for it.}
	\label{tab:emergence2}
\end{table*}

\subsection{Experiment 4}

Table~\ref{tab:witness} gives the accuracy on uncovered types for shares of witness prompts from $0.03$ to $30$ per cent and the accuracy under the fixed witness set for tokens with and without a witness prompt. The fixed witness set covers two of the thirty uncovered types of D1, and the accuracy over all uncovered types stays at $0.29$. The accuracy is $0.96$ on these two types, against $0.00$ with plain training. On the other $28$ types, it is $0.24$, against $0.30$ with plain training. In Table~\ref{tab:supply} the semantic loss gives $0.28$ and $0.29$ against $0.28$ for plain training in D1. The fixed program with the role as concept reaches $0.47$, the value of the example lookup, which is right on $14$ of the $30$ uncovered types. Unseen tokens are solved only by the relational bottlenecks and, without bias, by the fixed programs, which reach $0.88$ or more in D3 and D4.

\begin{table*}[t]
	\centering
	\small
	\setlength{\tabcolsep}{2.1pt}
	\begin{tabular}{@{}llccccccccccc@{}}
		\toprule
		& & & \multicolumn{2}{c}{Uncovered types} & \multicolumn{4}{c}{Unseen tokens} & \multicolumn{4}{c}{Interchange, size one} \\
		\cmidrule(lr){4-5}\cmidrule(lr){6-9}\cmidrule(l){10-13}
		Condition & Thm.~\ref{thm:supply} & Identified & D1 & D2 & D1 & D2 & D3 & D4 & D1 & D2 & D3 & D4 \\
		\midrule
		Labels only &  & no & 0.28 & 0.40 & 0.50 & 0.51 & 0.50 & 0.49 & 1.00 & 1.00 & 0.77 & 1.00 \\
		Semantic loss, role & (a) & no & 0.28 & 0.38 & 0.50 & 0.50 & 0.51 & 0.50 & 1.00 & 1.00 & 0.98 & 1.00 \\
		Semantic loss, labels & (a) & no & 0.29 & 0.39 & 0.50 & 0.50 & 0.50 & 0.50 & 1.00 & 1.00 & 1.00 & 0.99 \\
		Fixed program, role & (b) & no & 0.47 & 0.65 & 0.50 & 0.55 & 0.88 & 1.00 & 1.00 & 1.00 & 1.00 & 1.00 \\
		Fixed program, labels & (b) & no & 0.71 & 0.66 & 0.53 & 0.66 & 0.91 & 1.00 & 1.00 & 1.00 & 1.00 & 1.00 \\
		Augmentation, all tokens & (c) & yes & 1.00 & 1.00 & 0.51 & 0.52 & -- & -- & 0.91 & 0.82 & -- & -- \\
		Augmentation, witnesses & (c) & yes & 1.00 & 1.00 & 0.52 & 0.51 & -- & -- & 1.00 & 0.95 & -- & -- \\
		Augmentation, fixed witness set & (c) & no & 0.29 & 0.62 & 0.50 & 0.51 & -- & -- & 0.99 & 1.00 & -- & -- \\
		Interchange training & (d) & no & 0.24 & 0.37 & 0.50 & 0.51 & 0.51 & 0.50 & 1.00 & 1.00 & 1.00 & 1.00 \\
		Interchange training, witnesses & (c), (d) & yes & 1.00 & 1.00 & 0.51 & 0.49 & -- & -- & 1.00 & 1.00 & -- & -- \\
		Rel.\ bottleneck, exact equality & (e) & yes & 1.00 & 1.00 & 1.00 & 1.00 & 1.00 & 1.00 & 1.00 & 1.00 & 1.00 & 1.00 \\
		Rel.\ bottleneck, learned sim. &  & open & 1.00 & 1.00 & 1.00 & 1.00 & 1.00 & 1.00 & 1.00 & 1.00 & 1.00 & 1.00 \\
		\bottomrule
	\end{tabular}
	\caption{Experiment 4. The column Identified states whether Theorem~\ref{thm:supply} guarantees the intended predictor among class-based predictors in the biased designs D1 and D2. The other columns give accuracy on uncovered types, accuracy on prompts whose example uses unseen tokens, and interchange accuracy along the difference of the role means. A dash marks a condition that needs exclusive tokens.}
	\label{tab:supply}
\end{table*}

\begin{table}[t]
	\centering
	\small
	\setlength{\tabcolsep}{3.5pt}
	\begin{tabular}{@{}lccccccc@{}}
		\toprule
		& \multicolumn{7}{c}{Share of witness prompts (per cent)} \\
		\cmidrule(l){2-8}
		Design & 0.03 & 0.1 & 0.3 & 1 & 3 & 10 & 30 \\
		\midrule
		D1 & 0.40 & 0.50 & 0.81 & 0.99 & 1.00 & 1.00 & 1.00 \\
		D2 & 0.83 & 0.96 & 0.99 & 1.00 & 1.00 & 1.00 & 1.00 \\
		\midrule
		& \multicolumn{7}{c}{Fixed witness set} \\
		\cmidrule(l){2-8}
		& \multicolumn{3}{c}{with} & \multicolumn{4}{c}{without} \\
		\midrule
		D1 & \multicolumn{3}{c}{0.98} & \multicolumn{4}{c}{0.94} \\
		D2 & \multicolumn{3}{c}{0.97} & \multicolumn{4}{c}{0.33} \\
		\bottomrule
	\end{tabular}
	\caption{Experiment 4. Top, accuracy on uncovered types as a function of the share of witness prompts in a batch. The share of 10 per cent is the condition of Table~\ref{tab:supply} with five seeds, and the other shares have three seeds. Bottom, accuracy under the fixed witness set on prompts whose last example token is an exclusive token in the role that is not its own, for tokens with a witness prompt and for tokens without one. The remaining slots are filled in the same way as during training, and in D1 such prompts belong to two of the $30$ uncovered types.}
	\label{tab:witness}
\end{table}

\subsection{Experiment 5}
Part A does not require training. In English, some word pairs have a customary order, such as \textit{salt and pepper} \citep{benor2006chicken}, so a word in such a pair has a preferred position. We measure each model's preference for each word pair and place the word pairs into examples in either the preferred order or the reverse order. This is the example-reversed test with roles from pretraining. An example lookup predicts lower accuracy with reverse order, especially for strongly preferred word pairs. No model shows lower accuracy with reverse order. The difference ranges from $0.2$ to $2.2$ percentage points, favoring reverse order, with a rank correlation of $-0.09$ to $0.14$ with preference strength (Table~\ref{tab:order}).

Part B creates exclusive classes through fine-tuning. Two classes, each containing $200$ words, fill one role each, a third class is never used, and a low-rank adapter \citep{hu2022lora} is trained on a two-rule task with two examples in the context. In 0, 1 or 10 per cent of the prompts, every slot is drawn from both classes. Before fine-tuning, Llama~3.1 solves each type, and the Gemma models reach $0.84$ to $1.00$. Gemma~2 with 9 billion parameters is only evaluated without fine-tuning. After fine-tuning, Llama~3.1 and Gemma~2 with 2 billion parameters achieve $1.00$ across all shares and types (Table~\ref{tab:pretrained}), and show neither lookup. The accuracy here only compares the logits of the two query words. This is sufficient to detect both lookups, since each lookup selects the wrong query word on the corresponding reversed type.

Part C extends the fine-tuning of this Gemma model to $10{,}000$ steps without data augmentation. Accuracy across all types remains at $0.995$ or higher.

Table~\ref{tab:order} gives part A and Table~\ref{tab:pretrained} gives parts B and C for the three tasks. Before fine-tuning Gemma~2 with 9 billion parameters reaches $0.98$ or more with two examples in context, and Gemma~2 with 2 billion parameters reaches $0.84$ to $0.91$. Accuracy after fine-tuning is $1.00$ on every type, for every task and every share. In part C the lowest accuracy of a single seed at a single checkpoint is $0.995$.

\begin{table}[t]
	\centering
	\small
	\setlength{\tabcolsep}{2.4pt}
	\begin{tabular}{@{}lccccc@{}}
		\toprule
		Model & Ex. & Pref. & Opp. & Difference & $\rho$ \\
		\midrule
		Gemma 2, 2B & 1 & 0.61 & 0.63 & $-1.6 \pm 1.6$ & $-0.09$ \\
		& 2 & 0.88 & 0.89 & $-1.6 \pm 1.2$ & $0.01$ \\
		Gemma 2, 9B & 1 & 0.76 & 0.78 & $-2.2 \pm 1.7$ & $0.02$ \\
		& 2 & 0.97 & 0.97 & $-0.3 \pm 0.7$ & $0.14$ \\
		Llama 3.1, 8B & 1 & 0.95 & 0.96 & $-0.5 \pm 1.1$ & $0.03$ \\
		& 2 & 1.00 & 1.00 & $-0.2 \pm 0.2$ & $0.09$ \\
		\bottomrule
	\end{tabular}
	\caption{Experiment 5, part A. Accuracy with the word pair of the example in the order that the model prefers (Pref.) and in the opposite order (Opp.), for one and two examples in context (Ex.). The difference, preferred minus opposite, is given in points of accuracy as the mean over the $166$ pairs with its $95$ per cent interval, and $\rho$ is the rank correlation between the strength of the preference and the difference.}
	\label{tab:order}
\end{table}

\begin{table*}[t]
	\centering
	\small
	\setlength{\tabcolsep}{4pt}
	\begin{tabular}{@{}lllccccccc@{}}
		\toprule
		Task & Model & Fine-tuning & Tr & FR & ER & QR & ES & QS & Un \\
		\midrule
		Two rules, 2 ex. & Gemma 2, 2B & none & 0.84 & 0.89 & 0.88 & 0.91 & 0.88 & 0.86 & 0.87 \\
		&  & 400 steps, 0\% & 1.00 & 1.00 & 1.00 & 1.00 & 1.00 & 1.00 & 1.00 \\
		&  & 400 steps, 1\% & 1.00 & 1.00 & 1.00 & 1.00 & 1.00 & 1.00 & 1.00 \\
		&  & 400 steps, 10\% & 1.00 & 1.00 & 1.00 & 1.00 & 1.00 & 1.00 & 1.00 \\
		&  & $10^4$ steps, lowest & 1.00 & 1.00 & 1.00 & 1.00 & 1.00 & 1.00 & 1.00 \\
		&  & $10^4$ steps, end & 1.00 & 1.00 & 1.00 & 1.00 & 1.00 & 1.00 & 1.00 \\
		& Gemma 2, 9B & none & 1.00 & 0.99 & 1.00 & 0.99 & 0.99 & 0.98 & 0.98 \\
		& Llama 3.1, 8B & none & 1.00 & 1.00 & 1.00 & 1.00 & 1.00 & 1.00 & 1.00 \\
		&  & 400 steps, 0\% & 1.00 & 1.00 & 1.00 & 1.00 & 1.00 & 1.00 & 1.00 \\
		&  & 400 steps, 1\% & 1.00 & 1.00 & 1.00 & 1.00 & 1.00 & 1.00 & 1.00 \\
		&  & 400 steps, 10\% & 1.00 & 1.00 & 1.00 & 1.00 & 1.00 & 1.00 & 1.00 \\
		\midrule
		Two rules, 1 ex. & Gemma 2, 2B & none & 0.60 & 0.63 & 0.64 & 0.66 & 0.63 & 0.62 & 0.63 \\
		&  & 400 steps, 0\% & 1.00 & 1.00 & 1.00 & 1.00 & 1.00 & 1.00 & 1.00 \\
		&  & 400 steps, 1\% & 1.00 & 1.00 & 1.00 & 1.00 & 1.00 & 1.00 & 1.00 \\
		&  & 400 steps, 10\% & 1.00 & 1.00 & 1.00 & 1.00 & 1.00 & 1.00 & 1.00 \\
		&  & $10^4$ steps, lowest & 1.00 & 1.00 & 1.00 & 1.00 & 1.00 & 1.00 & 1.00 \\
		&  & $10^4$ steps, end & 1.00 & 1.00 & 1.00 & 1.00 & 1.00 & 1.00 & 1.00 \\
		& Gemma 2, 9B & none & 0.72 & 0.75 & 0.76 & 0.78 & 0.76 & 0.74 & 0.73 \\
		& Llama 3.1, 8B & none & 0.98 & 0.97 & 0.98 & 0.98 & 0.98 & 0.99 & 0.99 \\
		&  & 400 steps, 0\% & 1.00 & 1.00 & 1.00 & 1.00 & 1.00 & 1.00 & 1.00 \\
		&  & 400 steps, 1\% & 1.00 & 1.00 & 1.00 & 1.00 & 1.00 & 1.00 & 1.00 \\
		&  & 400 steps, 10\% & 1.00 & 1.00 & 1.00 & 1.00 & 1.00 & 1.00 & 1.00 \\
		\midrule
		Length five, 1 ex. & Gemma 2, 2B & none & 0.70 & 0.72 & 0.72 & 0.73 & 0.73 & 0.72 & 0.69 \\
		&  & 400 steps, 0\% & 1.00 & 1.00 & 1.00 & 1.00 & 1.00 & 1.00 & 1.00 \\
		&  & 400 steps, 1\% & 1.00 & 1.00 & 1.00 & 1.00 & 1.00 & 1.00 & 1.00 \\
		&  & 400 steps, 10\% & 1.00 & 1.00 & 1.00 & 1.00 & 1.00 & 1.00 & 1.00 \\
		&  & $10^4$ steps, lowest & 1.00 & 1.00 & 1.00 & 1.00 & 1.00 & 1.00 & 1.00 \\
		&  & $10^4$ steps, end & 1.00 & 1.00 & 1.00 & 1.00 & 1.00 & 1.00 & 1.00 \\
		& Gemma 2, 9B & none & 0.78 & 0.82 & 0.78 & 0.81 & 0.81 & 0.81 & 0.82 \\
		& Llama 3.1, 8B & none & 0.94 & 0.97 & 0.96 & 0.96 & 0.95 & 0.96 & 0.98 \\
		&  & 400 steps, 0\% & 1.00 & 1.00 & 1.00 & 1.00 & 1.00 & 1.00 & 1.00 \\
		&  & 400 steps, 1\% & 1.00 & 1.00 & 1.00 & 1.00 & 1.00 & 1.00 & 1.00 \\
		&  & 400 steps, 10\% & 1.00 & 1.00 & 1.00 & 1.00 & 1.00 & 1.00 & 1.00 \\
		\bottomrule
	\end{tabular}
	\caption{Experiment 5, parts B and C. Accuracy on the training-like (Tr), fully reversed (FR), example-reversed (ER), query-reversed (QR), example-same-class (ES) and query-same-class (QS) types and on unused words (Un), for the two-rule task with two examples and with one example in context and for the pair ABABA and ABABB with one example. The percentage is the share of fine-tuning prompts that draw every slot from both classes. The runs with $10^4$ steps have a share of zero, and the row marked lowest gives, for each type, the mean over seeds of the lowest accuracy among the $24$ checkpoints. The lowest value of a single seed at a single checkpoint is $0.995$.}
	\label{tab:pretrained}
\end{table*}
	
\end{document}